\documentclass{article}
\ifdefined\pdfsuppressptexinfo\pdfsuppressptexinfo=-1\fi
\usepackage[T1]{fontenc}
\usepackage{iclr2027_conference,times}
\usepackage{hyperref}
\usepackage{url}
\usepackage{booktabs}
\usepackage{graphicx}
\usepackage{multirow}
\usepackage{xcolor}
\usepackage{colortbl}

\usepackage{needspace}

\title{Residual Family Augmentation for Detecting Images from High-Fidelity Autoencoders}

\author{%
GeunWoo Bae$^{1}$,
YoungJoon Yoo$^{1,2}$\thanks{Corresponding author.}\\
$^{1}$Department of Artificial Intelligence,
Chung-Ang University, Seoul, Korea\\
$^{2}$SNUAILAB Co., Ltd., Seoul, Korea\\
{\ttfamily\small \{yellower21,yjyoo3312\}@cau.ac.kr}
}

\usepackage{capt-of}

\iclrfinalcopy

\begin{document}
\maketitle

\begin{abstract}
AI-generated image (AIGI) detection has advanced rapidly, yet on the newest text-to-image models even robust detectors degrade sharply.
In this paper, we find that the reconstruction residuals (the difference between a photograph and its autoencoder reconstruction) of different autoencoders share one pattern and differ mainly in amplitude and spatial scale. From this property, we derive a diagnostic, the \textit{Residual Scaling Sweep}, and a simple remedy.
The sweep shows that most detectors trained with existing recipes respond only near the magnitude and the sign of their training residual, and they fail to keep up with recent generators, which leave particularly weak residuals at finer scales.
We therefore propose \textit{Residual Family Augmentation}: the residual is added back to the photograph within a bounded range of magnitudes and at both signs, all labeled fake, plus a second reconstruction pass.
The detector then no longer depends on the magnitude or sign of one residual and responds across that range, including the weaker residuals of autoencoders never seen in training.
Notably, we find that simply halving the patch of the pretrained backbone, which adds no parameter, restores the residual to scales the backbone retains, and the augmentation reaches its full gain only with the halved patch.
Trained on a single older autoencoder, our detector leads seven public detectors by five points or more in mean balanced accuracy over eleven sets from the newest generators, while remaining competitive with the best baseline across public benchmarks. Code and data: \href{https://gwb21.github.io/RFA}{\nolinkurl{gwb21.github.io/RFA}}.
\end{abstract}

\section{Introduction}
\label{sec:intro}
Existing AI-generated image (AIGI) detectors, trained on real photographs and their reconstructions labeled fake, generalize to a wide range of latent generators \citep{rajan2025aligned, guillaro2025bfree, dda2025}.
On recent generators, typically built on a latent autoencoder, the accuracy of these detectors drops sharply, and on the newest it falls to chance.
Unlike these detectors, which learn the residual of one decoder, we aim to read the residuals of unseen decoders, starting from a property that prior work does not exploit: autoencoder residuals share one pattern and differ mainly in amplitude and spatial scale.

\begin{figure}[t]\centering
\includegraphics[width=\linewidth]{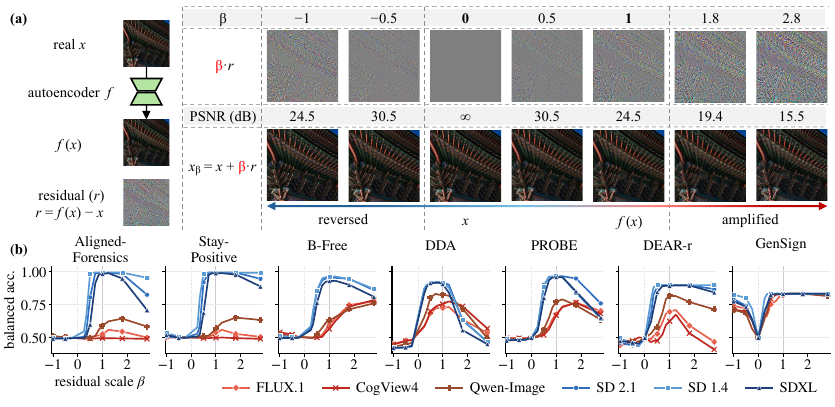}
\caption{
(a)~Residual Scaling Sweep: one decoder's residual added back to the photograph at scale $\beta$; $\beta$ and $-\beta$ change the image by the same amount (equal PSNR) and differ in sign. Residuals at $4\times$.
(b)~ Seven public detectors on the sweep: older 4-channel decoders in blue, newer decoders with 16 or more latent channels in red; one line per decoder.}
\label{fig:beta}
\end{figure}

The reconstruction residual of a decoder is the difference between a photograph and its reconstruction by that decoder's autoencoder. The \textit{Residual Scaling Sweep} rescales the residual of a decoder at test time and reads each detector's response (Figure~\ref{fig:beta}).
We add the residual back to the photograph at scale $\beta$: $\beta=0$ gives the photograph, $\beta=1$ its reconstruction, and $\pm\beta$ change the image by the same amount with opposite sign.
On this sweep, six of the seven public detectors show one of two dependencies: they follow the residual magnitude, or they rise only for the signed pattern of the training decoder.
Either way, most respond well to older decoders but far worse to the newest, whose residuals are the faintest and the finest.
Both dependencies come from the training data: the standard recipe offers one fake per photograph, the reconstruction, so the detector learns the magnitude and the signed pattern of that single point first.
Indeed, our detector under the standard recipe repeats the same failures, and scaling the residual during training largely removes both, all other settings held fixed.
\textit{We therefore train not on one point of the residual, but on the family of images it spans.}

The \textit{family} alone does not suffice: a residual the backbone cannot resolve is not learned at any magnitude.
Newer decoders write the shared residual weaker and finer.
On the newest decoders, a third to a half of the residual lies at scales of a few pixels, which vision transformers are known to attenuate \citep{park2022how, wang2022antioversmoothing, bai2022hat}.
Notably, resampling the patch of the pretrained backbone to a finer size restores the residual to scales the backbone retains, while adding no parameter; we call this step \textit{Patch Resampling}.
With the resampled patch, however, the public detectors gain at most six points, and our detector under the standard recipe keeps both dependencies of the sweep; the family above is still needed.

Based on the above findings, we propose \textit{Residual Family Augmentation}, a training scheme for the \textit{resampled patch}: Patch Resampling lets the finer residual reach the network, and the family widens the training residuals in magnitude and in sign so that the network reads it across that range.
We add the residual back to the photograph within a bounded range of magnitudes and at both signs and label every result fake, and we pass the reconstruction through the autoencoder once more for a fake example the decoder itself produced.
Nothing else changes: the same photographs, the same single decoder, the same binary loss.
A feature tied to the residual magnitude now sees the same label at every magnitude, and a feature matched to the signed pattern sees the pattern reversed with the same label.
The range brackets the weaker residuals of recent decoders, although those decoders never appear in our training data.
In summary, our core contribution is a set of findings on the residual and a simple yet effective solution, as follows:
\begin{itemize}
    \item We diagnose the failure with the \textit{Residual Scaling Sweep}, a test-time rescaling of the reconstruction residual: most existing detectors depend on the magnitude or on the signed pattern of their training residual, and both dependencies come from training on a single reconstruction per photograph.
    \item We identify an overlooked patch-size mismatch: the residuals of recent generators concentrate at scales the pretrained filters attenuate, and \textit{Patch Resampling}, adding no parameter, restores them to scales the backbone retains.
    \item We propose \textit{Residual Family Augmentation} for the resampled patch: residuals added back within a bounded range of magnitudes and at both signs, all labeled fake, plus a second reconstruction pass, so that the detector responds across the range of the newest decoders.
    \item On 67 generator sets from eight benchmarks, our detector, trained on a single older autoencoder, leads seven public detectors by five points or more on recent generators, and neither the training photographs nor Patch Resampling alone reproduces the full gain.
\end{itemize}

\clearpage
\section{Related Work}
\label{sec:related}
\paragraph{Reconstruction-based AIGI detectors.}
\looseness=-1 Training on real images and their autoencoder reconstructions removes content bias from the real/fake split \citep{rajan2025aligned}, and Stay-Positive constrains the weights of the last layer to be non-negative, so that the score rises only with features that indicate a generated image, on the same data \citep{rajan2025staypositive}; B-Free adds self-conditioned reconstructions and content augmentation \citep{guillaro2025bfree}, DDA aligns pixel and frequency statistics \citep{dda2025}, and DRCT uses reconstructions as hard contrastive samples \citep{chen2024drct}.
Others vary the source of the residual: PROBE adds detector-guided hard samples \citep{probe2026}, DEAR prunes channels located with inpainted photographs \citep{dear2026}, GenSign reconstructs through randomly varied architectures \citep{fei2026dair}, DID classifies first- and second-order reconstruction errors \citep{qi2026did}, and \citet{liu2026finalcomponent} pass photographs through the final component of the generator.
All train at the reconstruction, and DDA also at blends of it with the photograph; we keep one older decoder and extend its residual beyond the reconstruction, to the opposite sign and to a second pass.
Section~\ref{sec:exp} compares with the three that release weights (PROBE, DEAR, GenSign).

\paragraph{Detector backbones and other cues.}
HiDA-Net feeds full-resolution tiles to a frozen CLIP backbone \citep{mu2026hidanet} and PPL trains on photographs with reconstructed patches \citep{yang2026ppl}; both keep the patch size of the pretraining. FlexiViT resamples the patch embedding to train one model at several patch sizes \citep{beyer2023flexivit}; we resample it instead to match the filter to the scale of the residual (Section~\ref{sec:resid}).
Classifiers read the traces of upsampling \citep{zhang2019detecting, durall2020watch, frank2020leveraging, tan2024npr} or learn the spectrum of real images \citep{karageorgiou2025spai}, and \citet{corvi2023intriguing} documented the spectral peaks of diffusion generators in the residual; our diagnostic varies the amplitude and sign of one such residual with its shape held fixed.
In shortcut learning, a classifier reads the cheapest predictive cue \citep{geirhos2020shortcut}; JPEG history and resolution are documented shortcuts \citep{grommelt2024fake}, benchmarks now pair fakes with photographs \citep{xiao2026xaigd} or test in the wild \citep{yan2025sanity, li2025aigibench}, and frozen CLIP probes \citep{ojha2023universal, cozzolino2024raising, koutlis2024rine}, reasoning-aligned distillation \citep{huang2026realign}, probabilistic prompts \citep{wang2026ppmclip} and energy scores \citep{cai2025dend} take routes without reconstruction training. We identify two dependencies inside the residual itself and widen the training family over them rather than penalizing them in the loss.

\section{Proposed Method}
\label{sec:read}
Our method starts from one property: autoencoder residuals share one pattern and differ mainly in amplitude and spatial scale. Patch Resampling addresses the scale (Section~\ref{sec:resid}), the Residual Scaling Sweep the resulting shortcuts (Section~\ref{sec:sweep}), and Residual Family Augmentation the amplitude and sign (Section~\ref{sec:method}).
Let $x$ be a photograph, $\mathrm{AE}(x)=D(E(x))$ its reconstruction by the encoder $E$ and decoder $D$ of a latent autoencoder, and $f_k(x)$ its $k$-th pass, $f_1(x)=\mathrm{AE}(x)$. The reconstruction residual is
\begin{equation}
r = \mathrm{AE}(x) - x .
\label{eq:resid}
\end{equation}
The residuals of different autoencoders are correlated: over eight autoencoders and 400 photographs, the first principal component carries 48\% of the variance with a positive loading on every autoencoder (Appendix~\ref{app:results}), so a detector trained on one autoencoder can respond to the residual of another.

\begin{figure}[t]\centering
\includegraphics[width=1.0\linewidth]{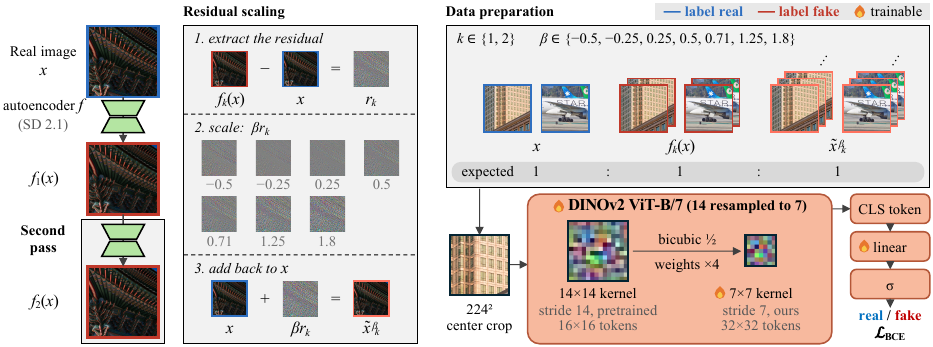}
\caption{Training of our detector with DINOv2 ViT-B/7, the ViT-B/14 backbone with its patch embedding resampled to 7 pixels (Section~\ref{sec:resid}). $f_k(x)$ is the $k$-th pass of the fixed SD 2.1 autoencoder and $\tilde{x}_k^{\beta}$ the image with its residual scaled (Section~\ref{sec:method}); residuals are shown at $8\times$.}
\label{fig:overview}
\end{figure}

\subsection{Patch Resampling}
\label{sec:resid}
Detectors built on pretrained vision transformers read the image through the patch embedding of the pretraining and keep its patch size \citep{ojha2023universal, koutlis2024rine, guillaro2025bfree, dda2025}.
This section measures what that layer does to the residual of a recent generator and resamples its filters to half their size, a step that adds no parameters.

\begin{figure}[t]\centering
\includegraphics[width=0.9\linewidth]{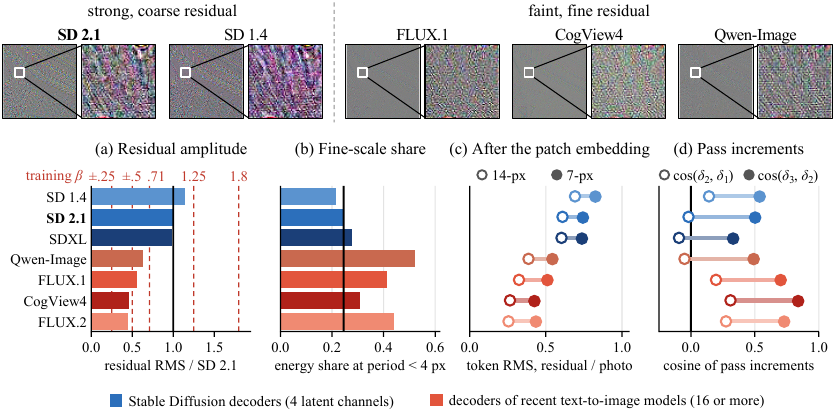}
\caption{Top: residuals of five decoders at $4\times$, with the flattest 64-px block at $12\times$. Bottom, seven decoders: (a)~amplitude relative to SD 2.1, with the training values of $\beta$; (b)~share of residual energy at periods below four pixels; (c)~token RMS of the residual after the DINOv2-B patch embedding, relative to the photograph, with 14-px (open) and 7-px (filled) filters; (d)~cosine between increments of successive passes, $\delta_2$ against $\delta_1$ (open), $\delta_3$ against $\delta_2$ (filled). Training decoder in bold.}
\label{fig:decoders}
\end{figure}

\paragraph{Recent residuals are weak twice.}
Autoencoders differ in the amplitude and the spatial scale of the residual (Figure~\ref{fig:decoders}). The Stable Diffusion residuals form patches of several pixels; the residuals of FLUX.1, FLUX.2, CogView4 and Qwen-Image are faint, at .45 to .64 of the SD 2.1 amplitude, and change from one pixel to the next, with .31 to .52 of their energy at periods below four pixels against .21 to .28 for Stable Diffusion (Figure~\ref{fig:decoders}a,b). A higher-fidelity autoencoder thus leaves a weaker residual, and a third to a half of it varies from one pixel to the next.
A vision transformer reads the image through the patch embedding, a bank of $14\times14$ filters at stride 14, so that every token is a weighted sum over 196 pixels, $t_k=\langle W_k,P\rangle+b_k$ for the pretrained filter $W_k$ and the patch $P$. The filters are tuned to natural images, and this sum is what a residual must pass before the first attention block. At the token level, the residual amplitude relative to the photograph is .61 for SD 2.1 and .26 to .39 for the four recent autoencoders (Figure~\ref{fig:decoders}c, open; Appendix~\ref{app:results}). The recent residual is therefore weak twice: in the pixels, and again after the filters that read it.

\paragraph{Patch Resampling.}
The \emph{resampled patch} is half the size of the pretrained patch: \emph{Patch Resampling} resamples every $14\times14$ filter $W_k$ of our ViT-B/14 to a $7\times7$ filter $\widetilde{W}_k = \mathcal{R}_{14\rightarrow7}(W_k)$, where $\mathcal{R}$ is bicubic resampling with the response to a constant input preserved (cf.~\citealp{beyer2023flexivit}), and applies $\widetilde{W}_k$ at stride 7 to the $7\times7$ block $Q$ under the patch:
\begin{equation}
t_k=\langle \widetilde{W}_k, Q\rangle+b_k.
\label{eq:equiv}
\end{equation}
The crop stays $224\times224$, the token grid becomes $32\times32$ with the positional embedding interpolated, and no parameter is added. Each token now covers 49 pixels in place of 196, so every period of the residual doubles relative to the filter, and the token-level amplitude rises to .74 for SD 2.1 and to .43 to .54 for the recent residuals (Figure~\ref{fig:decoders}c, filled): 1.4 to 1.7 times more passes. The step applies to any vision transformer, in training and inference; the cost is four times the tokens, 214 GFLOPs per image against 47 (Table~\ref{tab:cost}). We write ViT-B/7 for the resampled backbone.

\begin{figure}[t]\centering
\includegraphics[width=0.97\linewidth]{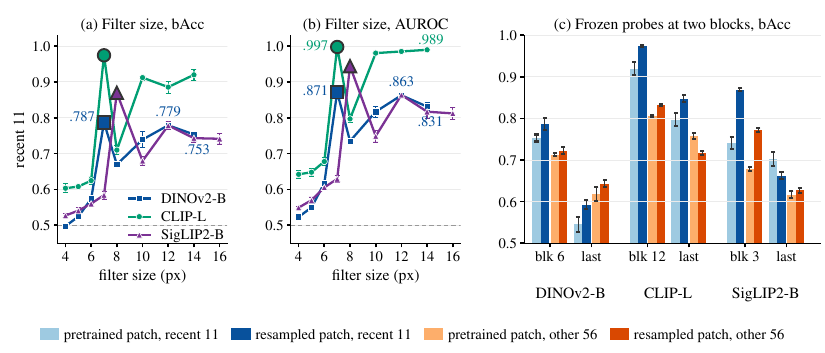}
\vspace{-1em}
\caption{\looseness=-1 Frozen linear probes on three backbones, mean over three seeds (bootstrap resamples of the training pairs); error bars: one standard deviation. (a)~Filter-size search at each backbone's best block (6, 12 and 3, as in (c)), bAcc at 0.5; (b)~the same search, AUROC; the outlined marker is half the pretrained size (14 px for DINOv2 and CLIP, 16 px for SigLIP2). (c)~Probes at the best and the last block with the pretrained and the resampled patch, on the recent and other 56 sets (Tables~\ref{tab:probe_layers}, \ref{tab:ksize}).}
\label{fig:patch}
\end{figure}

\begin{table}[t]\centering
\caption{Fine-tuning at five patch sizes (standard recipe, three seeds). Recent 11: bAcc at 0.5 (mean $\pm$ sd), AUROC and TPR at 1\% FPR. Validation: bAcc on a training split with no test image. $^{*}$Pretrained size; bold: half. Full results in Table~\ref{tab:ftladder_full}.}
\label{tab:ftladder}
\footnotesize\setlength{\tabcolsep}{2pt}\renewcommand{\arraystretch}{1.05}
\begin{tabular*}{\linewidth}{@{\extracolsep{\fill}} l l l cccccc}
\toprule
Backbone & Set & Metric & 7 px & 8 px & 10 px & 12 px & 14 px & 16 px \\
\midrule
DINOv2-B & Recent 11 & bAcc & \textbf{.921$\pm$.005} & .801$\pm$.004 & .844$\pm$.011 & .865$\pm$.005 & .828$\pm$.004$^{*}$ & -- \\
 &  & AUROC & \textbf{.982} & .938 & .949 & .966 & .938$^{*}$ & -- \\
 &  & TPR@1\% & \textbf{.862} & .601 & .708 & .770 & .648$^{*}$ & -- \\
 & Validation & bAcc & \textbf{.926} & .836 & .875 & .904 & .881$^{*}$ & -- \\
\midrule
SigLIP2-B & Recent 11 & bAcc & -- & \textbf{.943$\pm$.006} & .775$\pm$.007 & .893$\pm$.002 & .858$\pm$.006 & .850$\pm$.004$^{*}$ \\
 &  & AUROC & -- & \textbf{.995} & .929 & .983 & .978 & .969$^{*}$ \\
 &  & TPR@1\% & -- & \textbf{.927} & .538 & .823 & .757 & .723$^{*}$ \\
 & Validation & bAcc & -- & \textbf{.936} & .787 & .900 & .866 & .848$^{*}$ \\
\midrule
CLIP-B & Recent 11 & bAcc & -- & \textbf{.980$\pm$.001} & .963$\pm$.007 & .975$\pm$.001 & .968$\pm$.003 & .966$\pm$.005$^{*}$ \\
 &  & AUROC & -- & \textbf{.999} & .996 & .998 & .997 & .997$^{*}$ \\
 &  & TPR@1\% & -- & \textbf{.976} & .940 & .968 & .960 & .951$^{*}$ \\
 & Validation & bAcc & -- & \textbf{.976} & .948 & .957 & .960 & .941$^{*}$ \\
\bottomrule
\end{tabular*}
\end{table}

The factor is a search result (Figure~\ref{fig:patch}a): frozen linear probes on three backbones peak at half the pretrained size (mean over three seeds; DINOv2 at 12 px is within one standard deviation), the smallest size that still computes the pretrained tokens (Table~\ref{tab:ksize}; Appendix~\ref{app:results}). The gain appears without fine-tuning and at the last block of DINOv2 and CLIP (Figure~\ref{fig:patch}c). Fine-tuning gives the same ranking of sizes: each of three ViT-B backbones is best at half its pretrained size, on the recent sets and on a validation split of the training data, and the size just above half falls below the pretrained size (Table~\ref{tab:ftladder}). The gain comes from the pixels under each token, not their number: a $448$ crop with the pretrained patch has the same grid and stays at the standard recipe (Table~\ref{tab:input}). Patch Resampling changes what the detector can read, not what it learns: it lifts the standard recipe from .828 to .921 (Table~\ref{tab:ladder}) and three of four released detectors at inference (Section~\ref{sec:results}), yet the response still follows the magnitude and the sign of the training residual, as the next section shows.

\needspace{12\baselineskip}
\subsection{Residual Scaling Sweep}
\label{sec:sweep}
Because decoders differ mainly in the amplitude of a shared residual, scaling one residual reproduces this difference without any generated image. The Residual Scaling Sweep measures which property of the residual a detector depends on by varying the residual of a photograph without changing the shape of the residual. For a residual scale $\beta\in[-1, 2.8]$ the sweep forms
\begin{equation}
x_\beta = x + \beta\, r = x + \beta\,(\mathrm{AE}(x) - x),
\label{eq:ladder}
\end{equation}
so that $x_0$ is the photograph and $x_1$ is the reconstruction. A value $\beta>1$ amplifies the residual, and a value $\beta<0$ adds the residual with the opposite sign, which sharpens the photograph beyond the original. The images $x_\beta$ and $x_{-\beta}$ differ from $x$ by the same power spectrum and differ from each other only in sign (Figure~\ref{fig:beta}a). We score $x_\beta$ against $x$ for eight decoders and at least 200 photographs at thirteen values of $\beta$ (Appendix~\ref{app:protocol}) and read three quantities: the \textit{amplitude response}, the gain in balanced accuracy from $\beta=0.25$ to $\beta=1$, which is steep for a detector that depends on the residual magnitude; the \textit{sign reading}, the AUROC of $x_{-0.5}$ against $x$, which is near $0.5$ for a detector matched to the signed pattern of one decoder and below $0.5$ for one that reads real-image statistics; and the \textit{decoder spread}, the range of balanced accuracy across decoders at matched damage (27~dB PSNR), which is large for a detector matched to one decoder.
Figure~\ref{fig:beta}b applies the sweep to seven public detectors: except for GenSign (Appendix~\ref{app:public_sweep}), each follows the magnitude of the residual or the signed pattern of its training decoder, and most read the recent decoders well below the older ones. DDA, PROBE and DEAR-r further rate a photograph sharpened by the reversed residual as more real than the original (AUROC .26, .37 and .38), so these three detectors use sharpness as a cue for real. Each shortcut costs accuracy on the recent sets, whose residuals are weaker and finer: the detectors that follow the pattern or the magnitude of the training residual reach .71 to .77 in bAcc, and those that use sharpness .83 to .90 (Table~\ref{tab:sa1b_recent11}).%

\paragraph{The sweep under the resampled patch.}
The sweep separates what \textit{patch resampling} repairs from what it leaves. We train our detector with the standard recipe, one reconstruction per photograph, with the original and the resampled patch. At $\beta=1$ the resampled patch narrows the gap between the older and the recent decoders from .28 to .09, so it removes most of the decoder spread; the other two readings do not change. On the recent decoders the same model scores .68 at $\beta=2.8$ and .50 at $\beta=-1$, so the response still depends on the magnitude and sign of the residual.
Both remaining dependencies come from the training data, not the backbone: the standard recipe offers one fake per photograph, the reconstruction, at one magnitude and one sign, and a detector trained on this single point has no reason to respond to another magnitude or the opposite sign. A detector therefore needs to read the shared pattern at any amplitude and sign, a requirement that most prior detectors miss.

\subsection{Residual Family Augmentation}
\label{sec:method}
Standard reconstruction training uses two points per photograph: $x$ with label real and $\mathrm{AE}(x)$ with label fake. The residual of a single decoder already spans the amplitude axis: scaling the residual by $\beta$ gives a weaker, stronger or reversed residual with the same pattern. To meet the requirement above, Residual Family Augmentation replaces the single fake point by a bounded family of images around it: the residual at several magnitudes and at both signs, and the residual of a second pass. The photographs, the single decoder, and the loss stay unchanged.
\paragraph{Residual scaling.}
Let $f_k(x)$ be the $k$-th pass of the autoencoder, $f_1(x)=\mathrm{AE}(x)$ and $f_2(x)=\mathrm{AE}(\mathrm{AE}(x))$, with residual $r_k = f_k(x) - x$. With probability $p_\beta = 0.5$ we replace $f_k(x)$ by
\begin{equation}
\tilde{x}_k^{\beta} = \mathrm{clip}\big(x + \beta\, r_k\big), \qquad \beta \sim \mathcal{U}\{-0.5,\,-0.25,\,0.25,\,0.5,\,0.71,\,1.25,\,1.8\},
\label{eq:family}
\end{equation}
and we keep the label fake. The scaling is applied at full resolution, before cropping and before any resampling, so that $x$ and $f_k(x)$ are pixel-aligned. The magnitudes span a factor of seven at both signs and bracket the residuals of the recent decoders, which have .45 to .64 of the SD 2.1 amplitude (Figure~\ref{fig:decoders}a): the detector sees residuals of that strength in training without seeing those decoders. The negative values label a reversed residual fake, so neither the sign of the residual nor an excess of high-frequency content marks a photograph. Real images are never scaled, and no single range of $\beta$ reproduces the gain of the full set (Table~\ref{tab:beta_range}).

\needspace{12\baselineskip}
\paragraph{Second pass.}
We pass the reconstruction through the same autoencoder once more and label $f_2(x)=\mathrm{AE}(\mathrm{AE}(x))$ fake. The scaled images $x+\beta r_1$ lie on one line through $x$ and $f_1(x)$; the second pass leaves this line and adds a direction that scaling the first residual cannot produce, whereas a third pass repeats the second at a smaller magnitude (Figure~\ref{fig:decoders}d; Appendix~\ref{app:design}). Two passes is therefore the smallest depth that adds a new direction. Each photograph contributes three items, $x$, $f_1(x)$ and $f_2(x)$, and residual scaling applies to both fake items, so that in expectation a photograph contributes one real item, one reconstruction and one scaled residual (Figure~\ref{fig:overview}); the real item has loss weight 2 (Appendix~\ref{app:protocol}). All models of Table~\ref{tab:ladder} further share a set of label-preserving augmentations, JPEG re-encoding, rescaling, and a sharpened-real control that keeps sharpness from becoming a fake cue, defined with their probabilities in Appendix~\ref{app:protocol}.

\section{Experiments}
\label{sec:exp}
\subsection{Experiment Setup}
\label{sec:setup}

\paragraph{Training Setup.}
Training reals are 53{,}725 SA-1B photographs at native resolution \citep{kirillov2023sam}; fakes are the reconstructions of the same photographs by a single 4-channel decoder (SD 2.1), after one and two passes.
No image of SDXL or of any decoder with 16 or more latent channels is used in training, so every number on these decoders below is zero-shot.
Following B-Free and DDA, our detector fine-tunes a DINOv2 ViT-B/14 \citep{oquab2024dinov2} with the resampled patch of Section~\ref{sec:resid}; all optimization and augmentation settings are in Appendix~\ref{app:protocol}.

\begin{figure}[t]\centering
\includegraphics[width=\linewidth]{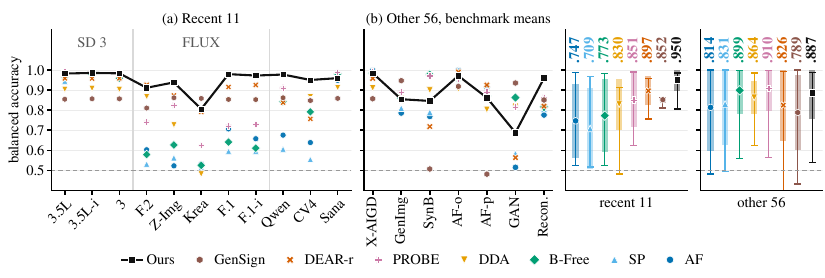}
\caption{bAcc at 0.5, our detector (line) against seven public detectors (markers): (a)~recent 11, (b)~other 56, benchmark means; right: mean, $\pm1$ sd, range. Names as in Table~\ref{tab:sa1b_recent11}; GenImg: GenImage; SynB: Synthbuster; AF-o, AF-p: AlignedForensics original and post-processed; Recon.: reconstructions of X-AIGD test photographs.}
\label{fig:results}
\vspace{2pt}\small

\captionof{table}{\looseness=-1 Recent generators: bAcc at 0.5 per generator, mean AUROC, TPR@1\%FPR and FPR on the real photographs. Backbones in parentheses with the patch size after the slash; best in bold, second best underlined. Our mean carries the standard deviation over three seeds. Gray rows apply the resampled patch at inference to the released weights; $\dagger$, $\ddagger$, $\S$ mark input sizes (Appendix~\ref{app:protocol}). AF, SP: AlignedForensics, Stay-Positive; F.: FLUX; Z-Img: Z-Image; CV4: CogView4; -i: iPhone-style.}
\label{tab:sa1b_recent11}
\scriptsize\setlength{\tabcolsep}{2.0pt}
\resizebox{\linewidth}{!}{%
\begin{tabular}{l ccccccccccc c c c c}
\toprule
& \multicolumn{3}{c}{SD 3 lineage} & \multicolumn{5}{c}{FLUX lineage} &  &  &  & & & & \\
\cmidrule(lr){2-4}\cmidrule(lr){5-9}
Model & 3.5L & 3.5L-i & 3 & F.2 & Z-Img & Krea & F.1 & F.1-i & Qwen & CV4 & Sana & Mean & AUROC & TPR@1\% & FPR \\
\midrule
\multicolumn{16}{l}{\textit{Official checkpoints}} \\
\quad AF (R50) & .974 & \textbf{.990} & .968 & .603 & .523 & .532 & .707 & .658 & .676 & .639 & .949 & .747 & .923 & .578 & .000 \\
\quad SP (R50) & .945 & .969 & .959 & .532 & .563 & .517 & .596 & .596 & .606 & .555 & .966 & .709 & .956 & .590 & .002 \\
\quad B-Free (DINOv2-B/14) & .967 & .978 & .960 & .579 & .627 & .525 & .641 & .611 & .844 & .792 & \underline{.982} & .773 & .829 & .514 & .033 \\
\rowcolor{gray!15} \quad\quad + resampled patch$^{\dagger}$ & .886 & .895 & .890 & .652 & .776 & .607 & .800 & .804 & .850 & .750 & .896 & .801 & .890 & .451 & .208 \\
\quad DDA (DINOv2-L/14) & .904 & .909 & .904 & .868 & .727 & .482 & .850 & .849 & .858 & \underline{.868} & .913 & .830 & .900 & .601 & .173 \\
\rowcolor{gray!15} \quad\quad + resampled patch$^{\ddagger}$ & .924 & .941 & .931 & .819 & .843 & .607 & .908 & .893 & .860 & .856 & .942 & .866 & .934 & .631 & .107 \\
\quad PROBE (DINOv2-L/14) & \textbf{.991} & \underline{.989} & \textbf{.987} & .742 & .825 & .625 & .722 & .729 & .911 & .853 & \textbf{.989} & .851 & .952 & .679 & .017 \\
\rowcolor{gray!15} \quad\quad + resampled patch$^{\ddagger}$ & \underline{.986} & .986 & .973 & .597 & .836 & .596 & .706 & .749 & .940 & .783 & \textbf{.989} & .831 & .934 & .661 & .009 \\
\quad DEAR-r (R50) & .959 & .958 & .959 & \underline{.927} & .874 & .792 & \underline{.916} & \underline{.926} & .838 & .757 & .958 & .897 & .957 & \underline{.705} & .080 \\
\quad GenSign (CLIP-L/14) & .855 & .857 & .857 & .811 & .862 & \underline{.859} & .854 & .853 & .862 & .848 & .859 & .852 & .955 & .118 & .280 \\
\rowcolor{gray!15} \quad\quad + resampled patch$^{\S}$ & .929 & .908 & .899 & \textbf{.943} & \underline{.914} & \textbf{.953} & .860 & .829 & \underline{.948} & .854 & .949 & \underline{.908} & \underline{.960} & .079 & .115 \\
\midrule
\multicolumn{16}{l}{\textit{Our method (DINOv2-B/7), by training photographs}} \\
\rowcolor{orange!12} \quad COCO 50k & .950 & .949 & .947 & .915 & .837 & .816 & .939 & .921 & .876 & .818 & .941 & .901 & .958 & .770 & .093 \\
\rowcolor{orange!12} \quad COCO 25k + LSUN 25k & .941 & .942 & .945 & .894 & .890 & .795 & .938 & .924 & .924 & .910 & .931 & .912 & .974 & .844 & .115 \\
\rowcolor{orange!12} \quad SA-1B (Ours) & .983 & .986 & \underline{.984} & .912 & \textbf{.939} & .806 & \textbf{.980} & \textbf{.973} & \textbf{.978} & \textbf{.951} & .960 & \textbf{.950}$\pm$.006 & \textbf{.980} & \textbf{.888} & .026 \\
\bottomrule\end{tabular}}\end{figure}

\paragraph{Evaluation Protocol.}
Every balanced accuracy uses the fixed threshold 0.5 (logit 0 for B-Free), as B-Free and DDA measure their competitors; AUROC and the false-positive rate on each benchmark's reals are reported alongside. Each image is scored on a single center crop, and no evaluation benchmark is used for checkpoint or threshold selection (Appendix~\ref{app:protocol}). We evaluate 67 generator sets: six public benchmarks, X-AIGD \citep{xiao2026xaigd}, GenImage \citep{zhu2023genimage}, Synthbuster \citep{bammey2024synthbuster}, the two AlignedForensics sets \citep{rajan2025aligned} and the GAN sets of ForenSynths \citep{wang2020cnn}, plus newT2I, six text-to-image models released after the baselines, and twelve reconstruction sets over the X-AIGD test photographs (Appendix~\ref{app:data}). Each set contributes 500 fake and 500 real images, paired where pairs exist. A generator is recent when its latent decoder has 16 or more channels and no baseline saw it in training; eleven sets qualify (Table~\ref{tab:sa1b_recent11}), the other 56 form the second group. Short names follow Table~\ref{tab:models}; (iPh.) marks the iPhone-style variant~of~a~generator.

\paragraph{Baseline Methods.}
We compare against seven public detectors that train mainly on photographs and their reconstructions: AlignedForensics \citep{rajan2025aligned}, Stay-Positive \citep{rajan2025staypositive}, B-Free \citep{guillaro2025bfree}, DDA \citep{dda2025}, PROBE \citep{probe2026}, DEAR \citep{dear2026} (DEAR-r checkpoint) and GenSign \citep{fei2026dair} (GenImage SD 1.4 checkpoint). Every baseline runs from its official checkpoint with its own preprocessing and threshold, without calibration (Appendix~\ref{app:protocol}). We additionally retrain AlignedForensics, Stay-Positive and DDA with their official recipes on our SA-1B photographs (Appendix~\ref{app:results}).

\subsection{Experimental Results}
\label{sec:results}

\paragraph{Results on recent generators.}
Table~\ref{tab:sa1b_recent11} compares our detector with seven public detectors on the eleven recent sets. Our detector attains the best balanced accuracy on five of the eleven sets and is within .008 of the best on the three SD 3 sets; its mean of .950 exceeds DEAR-r, the strongest baseline, by 5.3 points and DDA by 12.0 points. Over the four earlier detectors the largest margins are on the FLUX lineage (FLUX.1 .980 against .850, Z-Image .939 against .727, Krea .806 against .532), where most of them are near chance at the fixed threshold. PROBE and DEAR-r narrow this gap and lead on the SD 3 lineage, Sana and FLUX.2 by at most .029; GenSign reaches .81 to .86 on every recent set and leads on Krea (.859), at a false-positive rate of .280. The standard deviation over the eleven sets is .053 for our detector, .014 for GenSign and .072 to .200 for the other baselines, so the gain is not concentrated in a few sets, and every number of our detector is zero-shot. Our detector also leads in AUROC and TPR at 1\% FPR. Krea is our weakest set although it shares the FLUX.1 decoder, which we detect at .980 on FLUX.1 and at .932 on its reconstructions; the deficit therefore does not come from the decoder residual, and we leave the cause open.

\paragraph{Results on the other generators.}
On the other 56 sets our detector reaches a mean of .887, below PROBE (.910) and B-Free (.899) and above the five other baselines (.789 to .864); Table~\ref{tab:sa1b_full} lists every generator and Figure~\ref{fig:results}b shows the means per benchmark. Without Residual Family Augmentation, the resampled patch alone reaches .824 on these sets (Table~\ref{tab:ladder}), so the family also raises accuracy beyond the recent generators. Our detector leads on the reconstruction sets (.960 against .862) and is within .03 of the best baseline on the older X-AIGD generators and the original AlignedForensics set; it trails on GenImage (.855 against .948 for GenSign), the post-processed AlignedForensics set (.862 against .926 for DEAR-r), Synthbuster (.846 against .977 for B-Free) and the GAN sets (.688 against .936 for GenSign). The deficit lies in generators without a learned latent decoder or with an undisclosed pipeline, GauGAN, BigGAN, DALL-E~3 and Firefly (.54 to .62), which are outside the target of this work. Our mean false-positive rate on the reals is .043, below B-Free (.060) and DDA (.163). Each baseline has its own strength, PROBE on the older and more varied generators, DEAR-r on the AlignedForensics sets and GenSign on GenImage and the GAN sets, and is weak elsewhere. The gap on the recent sets is not a matter of training photographs: retraining AlignedForensics, Stay-Positive and DDA on our SA-1B photographs with their own autoencoders (Table~\ref{tab:sa1b_full}) moves them to .820, .798 and .823 on the recent sets, and none reaches our .950; retrained Stay-Positive has a false-positive rate of .383 and falls to .663 on the other 56.

\needspace{6\baselineskip}
\paragraph{Resampled patch at inference and training photographs.}
The gray rows of Table~\ref{tab:sa1b_recent11} apply the resampled patch at inference to the released weights, without retraining. DDA rises from .830 to .866 on the recent sets and its false-positive rate falls from .173 to .107; GenSign rises from .852 to .908 and its false-positive rate falls from .280 to .115; B-Free rises by .03 at a false-positive rate of .208; PROBE, fine-tuned on 336-pixel tiles, falls by .02. On the other 56 sets only DDA gains, the others being tuned to the pretrained kernel. The substitution points in the direction of Section~\ref{sec:resid}; the gain is realized in training, where our detector reaches .950 and .887 on the recent and the other sets. The last block trains our method on the photographs of DDA (COCO 50k) and on photographs matching AlignedForensics (COCO 25k + LSUN 25k): .901 and .912, above every official checkpoint, so the lead does not require SA-1B, which adds a further .04 to .05. With the SD 1.4 autoencoder of AlignedForensics and Stay-Positive in place of SD 2.1, our method reaches .942 (Appendix~\ref{app:design}), so each baseline is exceeded with the autoencoder it was trained on.

\begin{figure}[t]\centering
\includegraphics[width=\linewidth]{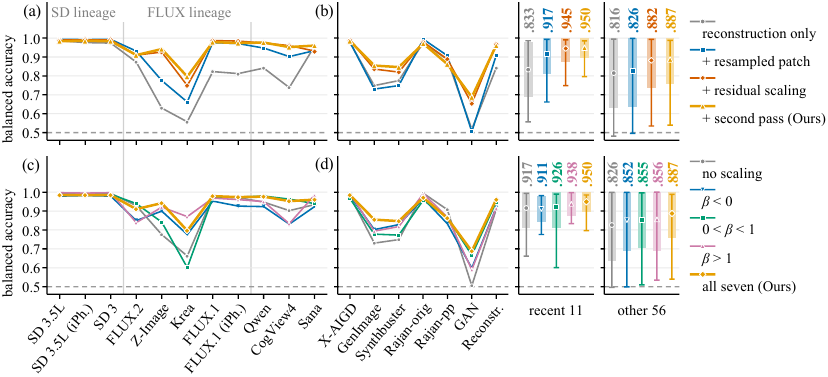}%
\vspace{-1em}
\caption{Ablation, first seed. (a)~bAcc per recent generator as the components of Table~\ref{tab:ladder} are added one at a time and (b)~the same models on the other 56 sets, mean per benchmark; (c,\,d)~the same for one training range of $\beta$ at a time. Right of each row: mean, $\pm1$~sd and range.}
\label{fig:ablation}
\end{figure}

\begin{table}[t]\centering\small
\caption{\looseness=-1 Ablation: components added one at a time; every cell is the mean over three training seeds, with the standard deviation in the summary columns. Recent 11: mean, standard deviation and minimum of bAcc at 0.5. Other 56: mean per benchmark and over the 56 sets. Benchmark abbreviations as in Figure~\ref{fig:results}. FPR on the reals of all benchmarks. AUROC, AP and TPR@1\%: Table~\ref{tab:ladder_metrics}.}
\label{tab:ladder}
\setlength{\tabcolsep}{2.8pt}
\resizebox{\linewidth}{!}{\begin{tabular}{l ccc cccccccc c}
\toprule
& \multicolumn{3}{c}{Recent 11} & \multicolumn{8}{c}{Other 56} & \\
\cmidrule(lr){2-4}\cmidrule(lr){5-12}
Training & Mean & Std & Min & X-AIGD & GenImg & SynB & AF-o & AF-p & GAN & Recon. & Mean & FPR \\
\midrule
Reconstruction only & .828$\pm$.004 & .146$\pm$.002 & .556$\pm$.004 & .978 & .752 & .778 & .969 & .888 & .517 & .843 & .816$\pm$.004 & .015$\pm$.002 \\
+ resampled patch & .921$\pm$.005 & .103$\pm$.006 & .673$\pm$.024 & .979 & .730 & .747 & \textbf{.988} & \textbf{.900} & .509 & .906 & .824$\pm$.002 & \textbf{.006$\pm$.001} \\
+ residual scaling & .948$\pm$.003 & .062$\pm$.007 & .780$\pm$.025 & \textbf{.990} & .835 & .831 & .978 & .885 & .663 & \textbf{.968} & .884$\pm$.002 & .039$\pm$.004 \\
+ second pass (Ours) & \textbf{.950$\pm$.006} & \textbf{.053$\pm$.004} & \textbf{.809$\pm$.014} & .986 & \textbf{.849} & \textbf{.843} & .973 & .870 & \textbf{.700} & .964 & \textbf{.889$\pm$.006} & .042$\pm$.000 \\
\bottomrule
\end{tabular}}
\vspace{1.0em}
\caption{\looseness=-1 Range of the residual scaling: each model trains with the listed $\beta$ values only. bAcc at 0.5, mean and minimum over the recent sets, FPR on their reals, AUROC and TPR at 1\% FPR, and the five recent sets where the models differ most; three-seed mean ($\pm$ sd for mean and AUROC).}
\label{tab:beta_range}
\setlength{\tabcolsep}{3.0pt}
\resizebox{\linewidth}{!}{\begin{tabular}{l l ccccc ccccc}
\toprule
& & \multicolumn{5}{c}{Recent 11} & \multicolumn{5}{c}{Per generator} \\
\cmidrule(lr){3-7}\cmidrule(lr){8-12}
Training $\beta$ & & Mean & Min & FPR & AUROC & TPR@1\% & Krea & Z-Img & CV4 & F.2 & Qwen \\
\midrule
none (one pass) & & .921$\pm$.005 & .673 & \textbf{.004} & .982$\pm$.004 & .862 & .673 & .786 & .899 & \textbf{.934} & .958 \\
$\beta<0$ & $\{-.5,-.25\}$ & .904$\pm$.019 & .781 & .030 & .951$\pm$.018 & .765 & .798 & .906 & .810 & .820 & .890 \\
$0<\beta<1$ & $\{.25,.5,.71\}$ & .924$\pm$.002 & .591 & .018 & .963$\pm$.002 & .848 & .591 & .845 & \textbf{.960} & .933 & \textbf{.981} \\
$\beta>1$ & $\{1.25,1.8\}$ & .934$\pm$.009 & .801 & \textbf{.004} & \textbf{.989$\pm$.003} & .886 & \textbf{.879} & .935 & .801 & .828 & .948 \\
all seven (Ours) & & \textbf{.950$\pm$.006} & \textbf{.809} & .026 & .981$\pm$.002 & \textbf{.895} & .809 & \textbf{.941} & .946 & .908 & .975 \\
\bottomrule
\end{tabular}}
\end{table}

\needspace{8\baselineskip}
\subsection{Ablation and Diagnostic Analysis}
\label{sec:analysis}

\paragraph{Ablation studies.}
\looseness=-1 Table~\ref{tab:ladder} adds the three components of our method one at a time, every cell the mean over three seeds; Figure~\ref{fig:ablation}a,\,b shows the same models per generator. Each component does a different job. The resampled patch raises the mean on the recent sets from .828 to .921 and by only $+.008$ on the other 56: it helps where the residual is small and fine. Residual scaling raises the recent mean to .948 and, beyond the mean, lowers the standard deviation from .103 to .062 and lifts the weakest set from .673 to .780, at a false-positive rate of .039. The second pass adds $+.002$ to the mean, within the spread over seeds, but lowers the standard deviation to .053 and raises the weakest set, Krea, to .809 and the GAN sets to .700; we keep it for uniformity, not for the mean. A third pass, another training autoencoder or another pooling change the recent mean by less than .01 (Appendix~\ref{app:design}). The components also depend on each other: without scaling the model responds only near the training amplitude (Section~\ref{sec:sweep}), whereas with scaling the recent decoders score .958 at $\beta=1$ and, outside the training band, .980 and .958 at $2.8$ and $-1$; without the resampled patch the full recipe closes only half of the sweep gap and trails under every post-processing (Appendix~\ref{app:robust}).

\paragraph{Range of the residual scaling.}
\looseness=-1 Table~\ref{tab:beta_range} trains the detector with one range of $\beta$ at a time (Figure~\ref{fig:ablation}c,\,d). No range alone reproduces the gain: the three models reach .904 to .934 against .921 without scaling (one pass) and .950 with the full set, because each range covers different generators. The model trained on the range above 1 has the highest AUROC but on the sweep responds only to amplified residuals (Table~\ref{tab:beta_sweep}). The negative values matter most: only the model trained on them responds at both signs of $\beta$ on the sweep, so they remove the dependence on the sign of the residual, at the cost of the false-positive rate (.030 against .004 for the values above 1; Appendix~\ref{app:beta_range}).

\begin{figure}[t]\centering
\includegraphics[width=0.85\linewidth]{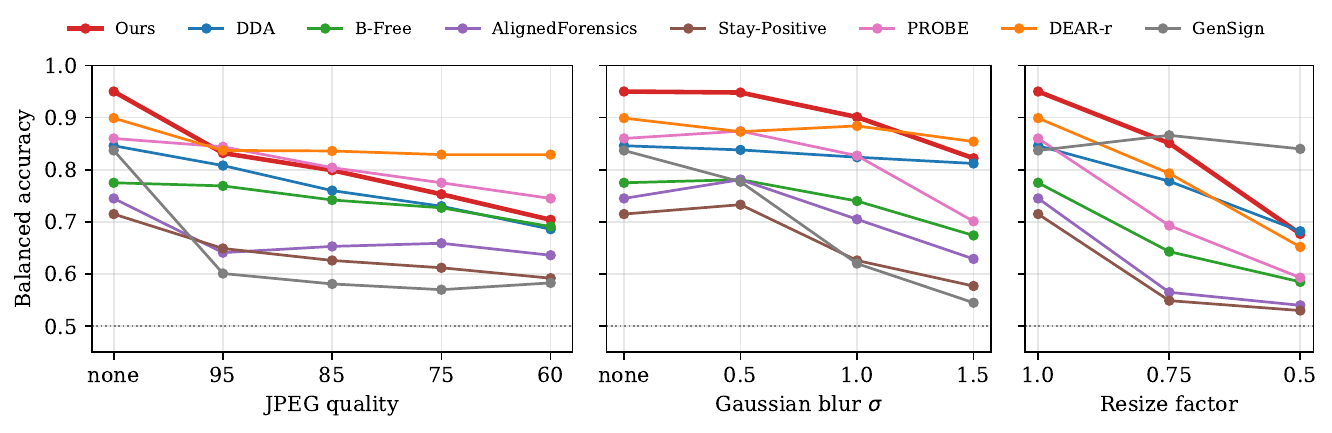}%
\caption{bAcc at 0.5 on the eleven recent sets under post-processing applied to real and generated images alike. 200 pairs per generator. AUROC and seen post-processing in Table~\ref{tab:robust_main}.}
\label{fig:robust}
\end{figure}
\needspace{6\baselineskip}
\subsection{Robustness to Post-processing}
\label{sec:robust}
Figure~\ref{fig:robust} applies JPEG compression, Gaussian blur and downscaling to real and generated images of the recent sets. Our detector is close to DEAR-r in mean AUROC (.897 against .900), is above the four transformer detectors, and leads under blur, absent from its training (Table~\ref{tab:robust_main}). DEAR-r, trained with strong JPEG augmentation, leads under JPEG at close to three times our false-positive rate (.082 against .030); at that rate, our TPR at quality 95 is higher (.786 against .762). Compression removes the fine residual that reconstruction-based detectors read: our loss grows as the residual amplitude falls ($\rho=-.73$), and augmentation as strong as that of DEAR-r adds only .009 (Appendix~\ref{app:robust}).

\section{Conclusion}
\label{sec:conclusion}
In this paper, we found that autoencoder residuals share one pattern and differ mainly in amplitude and spatial scale, and showed that most prior detectors rely on the amplitude or sign of one decoder's residual.
We proposed two simple components: Patch Resampling covers the scale, and Residual Family Augmentation covers the amplitude and sign.
Trained on a single older autoencoder, our detector leads seven public detectors on recent generators, while remaining competitive across public benchmarks.
The Residual Scaling Sweep needs no generated images, and we expect that it can serve as a standard check for reconstruction-trained detectors.
Appendix~\ref{app:limitations} discusses the limitations.

\clearpage

\subsection*{AI use statement}
In this work, we used generative AI tools to polish the English text, correct grammar, and improve readability, and for retrieval and discovery, namely searching for and summarizing related work.
We also used them in research ideation and execution: for feedback on experimental design and on the interpretation of results in discussion with the authors, and for writing and debugging the training, evaluation, and analysis code, the figures, and the LaTeX tables.
We have not used generative AI tools for generating datasets beyond the images of the generators under study, or for proving mathematical claims, which this work does not make.
We have reviewed all AI-assisted work.
Every experimental number in this paper was produced by runs the authors launched and logged, AI-assisted code was checked by the authors on held-out data and by inspection of its outputs, and every reference was checked against the original paper.
We take responsibility for the final content of this work, including text, claims or artifacts produced with the aid of generative AI.

\subsection*{Ethics statement}
This work studies the detection of AI-generated images, which supports the integrity of visual media. All real images come from publicly released datasets under their respective licenses; no new data involving human subjects were collected. Detectors of this kind can produce false accusations, and we report false-positive rates on real photographs throughout so that deployment thresholds can be chosen with that risk in view.

\subsection*{Reproducibility statement}
Section~\ref{sec:resid} defines Patch Resampling, Section~\ref{sec:sweep} the diagnostic, Section~\ref{sec:method} the augmentation, and Appendix~\ref{app:protocol} every training setting. Data construction (real sources, minimum-size filters, no resampling, leakage checks against evaluation sets by file hash and identifier) is given in Appendix~\ref{app:data}. Per-image scores for every benchmark, the fixed evaluation manifests, and the training identifier lists will be released with the code.

\section*{Acknowledgement}
This work was supported by the Institute of Information
\& Communications Technology Planning \& Evaluation (IITP)
grant funded by the Korea government (MSIT)
[RS-2021-II211341, Artificial Intelligence Graduate School
Program (Chung-Ang University), and RS-2022-II220124,
Development of Artificial Intelligence Technology for
Self-Improving Competency-Aware Learning Capabilities].

\bibliography{iclr2027_conference}
\bibliographystyle{iclr2027_conference}
\clearpage
\appendix

\section{Data construction}
\label{app:data}
\paragraph{Real images.}
Our training reals are photographs from SA-1B \citep{kirillov2023sam}, drawn from sixteen archive shards.
Each photograph is kept at its native resolution (short side about 1{,}500 pixels), and a 512$\times$512 center crop is taken without any resampling; photographs with a short side below 512 are dropped.
The pool has 53{,}725 images, of which 200 are held out for validation.
No evaluation photograph is used for training.
\paragraph{Reconstructions.}
Each real crop is encoded and decoded once ($\times$1) and twice ($\times$2) with the SD 2.1 autoencoder \citep{rombach2022ldm}, in 32-bit precision, and stored as PNG so that no compression is applied between steps.
\paragraph{The SD 2.1 autoencoder.}
SD 2.1 is the autoencoder shipped with Stable Diffusion 2.1, distributed as \texttt{sd-vae-ft-mse}; it is the autoencoder of the training data of B-Free, DDA and PROBE, so three of the seven baselines share our training decoder.

\paragraph{Generators and autoencoders.}
\label{app:models}
Table~\ref{tab:models} lists every generator and autoencoder that this paper names, with the name used in the tables and the source of the weights. The six newT2I generators are run with the public pipeline of each model at about one megapixel, with the X-AIGD prompt of the same identifier and a fixed seed; the images are stored as PNG. The X-AIGD generators keep the names of \citet{xiao2026xaigd}: SD 3.5L is Stable Diffusion 3.5 Large, HYDiT 1.2 is HunyuanDiT v1.2, the two iPhonePhoto sets apply a LoRA to FLUX.1 and SD 3.5L, and SDXL RE (Realism Engine) and SD 1.5 RV (Realistic Vision) are community fine-tuned checkpoints.

\begin{table}[h]\centering\footnotesize
\caption{Generators and autoencoders named in this paper. Latent: number of latent channels and spatial reduction factor.}
\label{tab:models}
\setlength{\tabcolsep}{4pt}
\resizebox{\linewidth}{!}{%
\begin{tabular}{l l l l}
\toprule
Name in tables & Model & Weights & Latent \\
\midrule
\multicolumn{4}{l}{\emph{newT2I generators}} \\
CogView4 & CogView4-6B & \texttt{THUDM/CogView4-6B} & 16, $f8$ \\
Krea & FLUX.1 Krea [dev] & \texttt{black-forest-labs/FLUX.1-Krea-dev} & 16, $f8$ (FLUX.1 VAE) \\
FLUX.2 & FLUX.2 [klein] 4B, distilled & \texttt{black-forest-labs/FLUX.2-klein-4B} & 32, $f16$ (FLUX.2 VAE) \\
Qwen & Qwen-Image & \texttt{Qwen/Qwen-Image} & 16, $f8$ \\
Sana & Sana 1.5 4.8B, 1024px & \texttt{Efficient-Large-Model/SANA1.5\_4.8B\_1024px} & 32, $f32$ (DC-AE) \\
Z-Image & Z-Image-Turbo & \texttt{Tongyi-MAI/Z-Image-Turbo} & 16, $f8$ (FLUX.1 VAE) \\
\midrule
\multicolumn{4}{l}{\emph{Reconstruction autoencoders}} \\
SD 2.1 (training) & Stable Diffusion 2.1 VAE & \texttt{stabilityai/sd-vae-ft-mse} & 4, $f8$ \\
SD 1.4 & Stable Diffusion 1.x VAE & \texttt{CompVis/ldm-text2im-large-256} (identical) & 4, $f8$ \\
SDXL & SDXL VAE & \texttt{stabilityai/sdxl-vae} & 4, $f8$ \\
FLUX.1 & FLUX.1 [dev] VAE & \texttt{black-forest-labs/FLUX.1-dev} & 16, $f8$ \\
FLUX.2 & FLUX.2 VAE & shipped with FLUX.2 [klein] 4B & 32, $f16$ \\
CogView4 & CogView4 VAE & shipped with CogView4-6B & 16, $f8$ \\
Qwen & Qwen-Image VAE & shipped with Qwen-Image & 16, $f8$ \\
DC-AE & DC-AE f32c32 (Sana 1.1) & \texttt{mit-han-lab/dc-ae-f32c32-sana-1.1} & 32, $f32$ \\
VQ-8, VQ-16 & LlamaGen tokenizers & \texttt{FoundationVision/LlamaGen} & VQ, $f8$ and $f16$ \\
Emu3 (VQ) & Emu3 vision tokenizer & \texttt{BAAI/Emu3} & VQ, $f8$ \\
Real-ESRGAN $4\times$ & Real-ESRGAN x4plus (control, no autoencoder) & \texttt{RealESRGAN\_x4plus} & -- \\
\bottomrule
\end{tabular}}
\end{table}

\paragraph{Evaluation sets.}
Table~\ref{tab:evalsets} lists the eight evaluation sets with the source of the generated and of the real images. Two of the sets are ours, newT2I and the reconstruction sets; the six others are public benchmarks used as released. The eleven recent sets of Table~\ref{tab:sa1b_recent11} come from two sources: five from X-AIGD (SD 3, SD 3.5L, SD 3.5L iPh., FLUX.1, FLUX.1 iPh.) and six from newT2I. Within a set, the scored images are the first 500 in sorted order of the paired identifiers when the real and the generated images are paired, and otherwise the first 500 real and the first 500 generated images in sorted file order; photographs that are among our training photographs are skipped, and no~random~draw is involved.
\begin{table}[h]\centering\footnotesize
\caption{Evaluation sets. Pairs: the real image is the photograph from which the generated image or the reconstruction was made.}
\label{tab:evalsets}
\setlength{\tabcolsep}{4pt}
\begin{tabular}{>{\raggedright\arraybackslash}p{2.6cm} c >{\raggedright\arraybackslash}p{3.7cm} >{\raggedright\arraybackslash}p{3.7cm} c}
\toprule
Set & Gen. & Generated images & Real images & Images per set \\
\midrule
X-AIGD\newline \citep{xiao2026xaigd} & 13 & X-AIGD test split & X-AIGD test photograph of the same identifier & 500 pairs \\
\addlinespace[1.5pt] newT2I (ours) & 6 & generated by us from the X-AIGD prompt of the same identifier & X-AIGD test photograph of the same identifier & 500 pairs \\
\addlinespace[1.5pt] Reconstructions (ours) & 12 & one pass of each of eleven autoencoders over the X-AIGD test photographs, and a Real-ESRGAN control & the same photograph & 500 pairs \\
\addlinespace[1.5pt] GenImage\newline \citep{zhu2023genimage} & 8 & GenImage test split & ImageNet photographs of the same generator folder & 500 / 500 \\
\addlinespace[1.5pt] Synthbuster\newline \citep{bammey2024synthbuster} & 9 & Synthbuster & RAISE-1k, shared by the nine generators & 500 / 500 \\
\addlinespace[1.5pt] AlignedForensics, original and post-processed\newline \citep{rajan2025aligned} & 6 + 6 & the LDM sets of the benchmark & the real images of the benchmark, original and post-processed & 500 / 500 \\
\addlinespace[1.5pt] ForenSynths GAN\newline \citep{wang2020cnn} & 7 & ForenSynths test split & the real images of each GAN folder & 500 / 500 \\
\bottomrule
\end{tabular}
\vspace{-9pt}\end{table}
\paragraph{newT2I.}
We generated the six newT2I sets with the public diffusers pipeline of each model in bfloat16, at the number of steps and the guidance scale recommended by each model card (Table~\ref{tab:newt2i}), for the first 500 identifiers of the X-AIGD test split in sorted order whose photograph is still available and is not among our training photographs. The prompt is the \texttt{original\_prompt} field of the X-AIGD test annotation of that identifier, a descriptive caption in sentence form. The resolution is the size of the X-AIGD image of the same identifier that is closest to 1.04 megapixels, rounded to the grid of the model (about one megapixel; for example $1344\times768$). The seed is 42 plus the index of the identifier. The images are stored as PNG. The paired real image is the X-AIGD test photograph of the same identifier, so every newT2I set has 500 pairs. The images were generated between July and December 2026.
\begin{table}[h]\centering\footnotesize
\caption{Generation settings of the newT2I sets (diffusers pipelines, bfloat16).}
\label{tab:newt2i}
\setlength{\tabcolsep}{5pt}
\begin{tabular}{l l c c}
\toprule
Model & Pipeline & Steps / guidance & Resolution grid \\
\midrule
CogView4-6B & CogView4Pipeline & 50 / 3.5 & 32 \\
FLUX.2 [klein] 4B & Flux2KleinPipeline & 4 / 1.0 & 32 \\
FLUX.1 Krea [dev] & FluxPipeline & 28 / 4.5 & 16 \\
Qwen-Image & QwenImagePipeline & 50 / 4.0 (true CFG) & 16 \\
Sana 1.5 4.8B & SanaPipeline & 20 / 4.5 & 32 \\
Z-Image-Turbo & ZImagePipeline & 9 / 0 & 16 \\
\bottomrule
\end{tabular}
\vspace{-8pt}\end{table}
\paragraph{Reconstruction sets.}
The twelve reconstruction sets use the X-AIGD test photographs with a short side of at least 512 pixels (1{,}605 of the 2{,}009 available test photographs), at a $512\times512$ center crop without resampling. Each crop passes once through one of eleven autoencoders (SD 2.1, SD 1.4, SDXL, FLUX.1, FLUX.2, CogView4, Qwen-Image, DC-AE, Emu3, VQ-8, VQ-16) and is stored as PNG. The twelfth set is a control with a learned upsampler but no autoencoder, Real-ESRGAN $4\times$: the crop is downscaled by four with a bicubic filter and upscaled by Real-ESRGAN x4plus back to 512 pixels (PSNR 22.1~dB to the crop). Each set is scored on the first 500 photographs in sorted order that are not among our training photographs, paired with the crop itself as the real image. None of these photographs is used in training.

\paragraph{Leakage.}
The identifier set of the training reals is intersected with that of every evaluation benchmark, and photographs in the intersection are excluded from evaluation.
The residual scaling sweep uses real photographs from the X-AIGD test split, none of which appears in training.

\section{Implementation details and evaluation protocol}
\label{app:protocol}
\label{sec:impl}
\textbf{Data.} The training reals are 53{,}725 SA-1B photographs \citep{kirillov2023sam}. Each photograph keeps the native resolution, and we take a $512\times512$ center crop without resampling. We reconstruct each crop once and twice with the SD 2.1 autoencoder in 32-bit precision and store the results as PNG (Appendix~\ref{app:data}).
We exclude 200 photographs and train on the remaining 53{,}525, that is 160{,}575 items. No image produced by a generator is used for training.

\textbf{Network.} Following B-Free and DDA, the detector fine-tunes a DINOv2 vision transformer \citep{oquab2024dinov2}. We use the ViT-B/14 variant with four registers, the backbone of B-Free, and train all of its parameters (86.2M after Patch Resampling). Patch Resampling (Section~\ref{sec:resid}) resamples the pretrained $14\times14$ patch-embedding filters to $7\times7$ by bicubic interpolation, multiplies the filters by four so that the response to a constant input is unchanged, a simpler variant of the pseudo-inverse resize of FlexiViT \citep{beyer2023flexivit}, and applies them with stride 7; the positional embedding is interpolated to the $32\times32$ token grid. We write ViT-B/7 for this backbone. The classifier reads the class token of the last block after the final layer normalization and applies one linear layer ($768\rightarrow1$) that outputs the logit; the same pooling is used in training and in inference. Averaging the class tokens of blocks 4, 6, 8 and 12 \citep{koutlis2024rine} in place of the final class token changes the mean balanced accuracy by less than .005 (Appendix~\ref{app:design}).

\textbf{Loss.} The label is 0 for a real item and 1 for every fake item: the reconstruction, the second pass, and every scaled image. The network outputs one logit, and the loss is the binary cross-entropy between the sigmoid of the logit and the label. Each photograph contributes one real item and two fake items, so a real item receives a weight of 2 and the two classes have equal mass. The decision threshold is 0.5 on the sigmoid output, that is a logit of 0.

\textbf{Optimization.} We use AdamW with a weight decay of $10^{-4}$ and layer-wise learning-rate decay with a factor of 0.75 over the 12 blocks: the head has a learning rate of $10^{-4}$, the last block $3\times10^{-5}$, and the patch and positional embeddings $9.5\times10^{-7}$. The learning rate follows a cosine schedule to zero without warm-up. The batch size is 16. One epoch is a random draw of 60{,}000 items without replacement (3{,}750 steps), and training runs for 16 epochs (60{,}000 steps) with bfloat16 autocast and a fixed seed. The budget is fixed in advance; we apply no early stopping and no validation-based model selection, and the final weights are the weights after the last step. One run takes 2.6 hours on one RTX PRO 5000 GPU (48 GB), with gradient checkpointing; two runs that share a node with two RTX 6000 Ada GPUs take 3.7 hours each.

\looseness=-1 \textbf{Augmentation.} Augmentations apply in training only, in the following order. (1)~Residual scaling (Eq.~\ref{eq:family}) on fake items, at $512\times512$ and in floating point; the clipping in Eq.~\ref{eq:family} touches 2.8\% of the channel values at $\beta=-0.5$ and 1.5\% at $\beta=1.8$, none for $0<\beta\le1$, at pixels the photograph already saturates, and at most 1\% of the values lose more than four levels (200 photographs). (2)~The sharpened-real control: with probability 0.3 a real item is replaced by its unsharp-masked version $a + s\,(a - G_\sigma(a))$, with $G_\sigma$ a Gaussian blur of $\sigma\sim\mathcal{U}(1,2)$ and $s\sim\mathcal{U}(0.5,1.5)$, clipped to $[0,255]$, and keeps the label real, so that sharpness alone does not mark an image as fake. (3)~Symmetric downscaling of real and fake items with probability 0.5, by a factor in $[0.5,0.9]$ and with a random interpolation kernel. (4)~Downscaling of real items alone with probability 0.3 and the same factors. (5)~A $224\times224$ center crop; with probability 0.2 the crop is instead taken at side $224/s$, $s\in[1.05,3]$, and upscaled to 224. (6)~JPEG re-encoding of real and fake items with probability 0.3: in half of these events a standard quantization table at quality in $[40,90]$ with random chroma subsampling, otherwise a quality in $[60,95]$. (7)~A second JPEG pass with probability 0.2 at quality in $[60,95]$. Every augmentation keeps the label. We apply no flip, rotation, blur, additive noise or color jitter to either class.

\textbf{Inference.} We score a single $224\times224$ center crop with the resampled patch, as in training; an image smaller than the crop is upscaled to the crop size.

\textbf{Thresholds.} Every balanced accuracy in this paper uses the fixed threshold 0.5 (logit 0 for B-Free) for every model; a deployed detector must commit to a threshold, so an output distribution that does not fit the threshold is a defect of the model, not of the measurement. No evaluation benchmark is used for checkpoint or threshold selection. The design choices of Section~\ref{sec:read} (the resampling factor, the set of $\beta$ values and the number of passes) were compared on the recent sets and are reported as ablations; the other 56 sets serve as the check that these choices are not specific to the recent group (Appendices~\ref{app:results} and~\ref{app:ablation}).

\textbf{Evaluation.} Each generator set is scored with 500 fake images and 500 real images of the same benchmark (Appendix~\ref{app:data}); on X-AIGD, newT2I, and the reconstruction sets each fake image is paired with the real photograph of the same identifier. All detectors, the baselines included, are scored by one pipeline on the same image lists.

\textbf{Baselines.} AlignedForensics (the Ours-Sync version), Stay-Positive (the version built on AlignedForensics), B-Free, and DDA run from the official checkpoints with the preprocessing of each method, at the fixed threshold and without calibration. The retrained rows of Table~\ref{tab:sa1b_full} use the public training code and recipe of each method; only the training set changes to our SA-1B photographs and their reconstructions by the autoencoder of each method (Appendix~\ref{app:results}).

\paragraph{Detectors published in 2026.} In Table~\ref{tab:sa1b_recent11}, backbones in parentheses are ResNet-50 (R50), DINOv2 ViT-B/14 and ViT-L/14 (DINOv2-B/L) and CLIP ViT-L/14 (CLIP-L); $\dagger$ marks 252-px windows, $\ddagger$ a 336-px crop or tiles and $\S$ a 224-px input. With the resampled kernel at inference, the five-window wrapper of B-Free keeps $36\times36$ tokens per window, so each window covers 252 pixels instead of 504 without resizing; DDA and PROBE keep their 336-pixel crop or tiles ($48\times48$ tokens); GenSign keeps its 224-pixel input ($32\times32$ tokens). PROBE runs from its released DINOv2-L checkpoint with its official protocol (non-overlapping $336$ tiles, mean logit, threshold .5); we run it in fp16 and upscale images whose short side is below 336, as for every detector. DEAR runs from the DEAR-r checkpoint (the AlignedForensics ResNet-50 with its pruned channels) and GenSign from its GenImage-SD 1.4 dual-stream checkpoint (CLIP ViT-L/14 with LoRA and an EfficientNet-B0 on the extracted signature), each with its own preprocessing and threshold and with the label convention of its released code.

\paragraph{Compute.}
Table~\ref{tab:cost} lists the inference cost of the resampled patch on one RTX 6000 Ada GPU at batch size 32 (FLOPs at batch 1, fp32). The resampled patch slightly reduces the parameter count (86.2M against 86.6M) and quadruples the number of tokens.
\begin{table}[h]\centering\small
\caption{Compute per image. Throughput and peak memory in fp32 (fp16 in parentheses).}
\label{tab:cost}
\setlength{\tabcolsep}{4pt}\begin{tabular}{l c c c c c}
\toprule
Model & Crop / patch & Tokens & GFLOPs & Images/s & Memory (GB) \\
\midrule
DINOv2 ViT-B/14 & 224 / 14 & 256 & 47.1 & 430 (1,720) & 0.73 (0.81) \\
DINOv2 ViT-B/7 (Ours) & 224 / 7 & 1,024 & 214.1 & 91 (339) & 1.78 (1.58) \\
DINOv2 ViT-B/14, $448$ crop (Table~\ref{tab:input}) & 448 / 14 & 1,024 & 214.8 & 88 (325) & 1.89 (1.69) \\
DDA, DINOv2 ViT-L/14 & 336 / 14 & 576 & 381.9 & 53 (194) & 2.17 (2.45) \\
\bottomrule
\end{tabular}
\vspace{-10.95pt}\end{table}

\paragraph{Residual scaling sweep.}
The sweep uses 200 real photographs from the X-AIGD test split (300 for our own models), none of which appears in training, and eight decoders (SD 2.1, SD 1.4, SDXL, FLUX.1, FLUX.2, CogView4, Qwen-Image, and LlamaGen VQ-16), with $\beta\in\{-1, -0.5, -0.25, 0, 0.25, 0.35, 0.5, 0.71, 0.85, 1, 1.25, 1.8, 2.8\}$.
The amplitude response is the mean over decoders of $\mathrm{bAcc}(\beta{=}1)-\mathrm{bAcc}(\beta{=}0.25)$; the sign reading is the AUROC of $x_{-0.5}$ against $x_0$; the decoder spread is the range of bAcc over decoders, each taken at the grid point whose PSNR is closest to 27~dB.
For a model trained with residual scaling the sign and spread readings are partly circular, since the model has seen scaled residuals of its own decoder in training; the $\beta=1$ AUROC on decoders absent from training is not, and it is the number we treat as evidence.

\section{Additional results}
\label{app:results}
\paragraph{Retraining the baselines on our photographs.}
AlignedForensics, Stay-Positive and DDA are retrained with their own public code and recipe, changing only the training set: the real images are our SA-1B photographs, and the fake images are the reconstructions of these photographs by the autoencoder of each method (the LDM autoencoder, identical to the SD 1.4 autoencoder, for AlignedForensics and Stay-Positive; SD 2.1 for DDA), produced with our reconstruction protocol (Appendix~\ref{app:data}); B-Free is not retrained because its fakes come from an inpainting pipeline rather than a reconstruction. Tables~\ref{tab:sa1b_full}--\ref{tab:sa1b_full3} give bAcc and AUROC for every generator of the eight evaluation sets (six public benchmarks, newT2I, and the reconstruction sets).

\begin{table*}[p]
\centering
\caption{Per-generator results for every generator of the eight evaluation sets (six public benchmarks, newT2I, and the reconstruction sets): bAcc at 0.5 and AUROC; 500 real and 500 paired fake images per generator; B-Free at its native logit threshold 0, all others at 0.5. Ours: the model of Table~\ref{tab:sa1b_recent11} (first seed). ``SA-1B'' rows are the baseline above them retrained with its own code and recipe on our SA-1B photographs and the reconstructions of these photographs by the autoencoder of the method. Best in bold, second best underlined; ties share the formatting.}
\label{tab:sa1b_full}
\fontsize{7.2}{8.2}\selectfont
\setlength{\tabcolsep}{0.30pt}
\renewcommand{\arraystretch}{1.00}
\begin{tabular*}{\textwidth}{@{\extracolsep{\fill}}l*{7}{cc}@{}}
\toprule
\multicolumn{1}{l}{\textbf{X-AIGD}}&\multicolumn{2}{c}{\textbf{FLUX.1}}&\multicolumn{2}{c}{\textbf{FLUX.1 iPh.}}&\multicolumn{2}{c}{\textbf{HunyuanDiT}}&\multicolumn{2}{c}{\textbf{Infinity}}&\multicolumn{2}{c}{\textbf{Lumina}}&\multicolumn{2}{c}{\textbf{PixArt-$\alpha$}}&\multicolumn{2}{c}{\textbf{SDXL}}\\
\cmidrule(lr){2-3}\cmidrule(lr){4-5}\cmidrule(lr){6-7}\cmidrule(lr){8-9}\cmidrule(lr){10-11}\cmidrule(lr){12-13}\cmidrule(lr){14-15}
{\textbf{Method}}&bAcc&AUROC&bAcc&AUROC&bAcc&AUROC&bAcc&AUROC&bAcc&AUROC&bAcc&AUROC&bAcc&AUROC\\
\midrule
AlignedForensics&.707&.948&.658&.944&\textbf{.996}&\textbf{1.00}&\textbf{1.000}&\textbf{1.00}&\textbf{.997}&\textbf{1.00}&\textbf{.999}&.998&.994&\textbf{1.00}\\
\quad SA-1B&.842&\underline{.990}&.750&.970&.991&\textbf{1.00}&.997&\textbf{1.00}&\textbf{.997}&\textbf{1.00}&.996&\textbf{1.00}&\underline{.996}&\textbf{1.00}\\
Stay-Positive&.596&.950&.596&.966&.988&\textbf{1.00}&\underline{.999}&\textbf{1.00}&\underline{.995}&.998&\underline{.997}&\textbf{1.00}&\textbf{.997}&\textbf{1.00}\\
\quad SA-1B&.804&.981&.805&\underline{.983}&.807&\textbf{1.00}&.807&\textbf{1.00}&.806&.997&.807&\textbf{1.00}&.807&\textbf{1.00}\\
B-Free&.641&.774&.611&.685&.985&\textbf{1.00}&.984&\textbf{1.00}&.985&\textbf{1.00}&.985&\textbf{1.00}&.985&\textbf{1.00}\\
DDA&.850&.932&.849&.932&.911&.996&.913&.998&.912&.998&.912&.998&.912&.998\\
\quad SA-1B&.765&.877&.690&.848&.962&\underline{.998}&.962&\underline{.999}&.964&\textbf{1.00}&.964&\underline{.999}&.963&\underline{.999}\\
PROBE&.722&.919&.729&.910&\underline{.993}&\textbf{1.00}&.993&\textbf{1.00}&.993&\textbf{1.00}&.993&\textbf{1.00}&.993&\textbf{1.00}\\
DEAR-r&\underline{.916}&.972&\underline{.926}&.980&.958&\textbf{1.00}&.959&\textbf{1.00}&.959&\underline{.999}&.959&\textbf{1.00}&.959&\textbf{1.00}\\
GenSign&.854&.946&.853&.938&.858&.960&.858&.985&.856&.958&.858&.965&.858&.966\\
\midrule
\textbf{Ours}&\textbf{.980}&\textbf{.998}&\textbf{.973}&\textbf{.995}&.982&\underline{.998}&.987&\textbf{1.00}&.988&\textbf{1.00}&.976&.995&.986&\underline{.999}\\
\bottomrule
\end{tabular*}
\vspace{2pt}
\begin{tabular*}{\textwidth}{@{\extracolsep{\fill}}l*{7}{cc}@{}}
\toprule
\multicolumn{1}{l}{\textbf{X-AIGD (cont.)}}&\multicolumn{2}{c}{\textbf{SDXL RE}}&\multicolumn{2}{c}{\textbf{SD 1.4}}&\multicolumn{2}{c}{\textbf{SD 1.5 RV}}&\multicolumn{2}{c}{\textbf{SD 3}}&\multicolumn{2}{c}{\textbf{SD 3.5L}}&\multicolumn{2}{c}{\textbf{SD 3.5L iPh.}}&\multicolumn{2}{c}{\textbf{Mean}}\\
\cmidrule(lr){2-3}\cmidrule(lr){4-5}\cmidrule(lr){6-7}\cmidrule(lr){8-9}\cmidrule(lr){10-11}\cmidrule(lr){12-13}\cmidrule(lr){14-15}
{\textbf{Method}}&bAcc&AUROC&bAcc&AUROC&bAcc&AUROC&bAcc&AUROC&bAcc&AUROC&bAcc&AUROC&bAcc&AUROC\\
\midrule
AlignedForensics&\underline{.998}&\textbf{1.00}&\textbf{1.000}&\textbf{1.00}&\textbf{1.000}&\textbf{1.00}&.968&.996&.974&\underline{.999}&\underline{.990}&.996&.945&.991\\
\quad SA-1B&.997&\textbf{1.00}&.997&\textbf{1.00}&.997&\textbf{1.00}&\textbf{.993}&\underline{.999}&\textbf{.997}&\textbf{1.00}&\textbf{.992}&.998&\underline{.965}&\underline{.997}\\
Stay-Positive&\textbf{.999}&\textbf{1.00}&\underline{.999}&\textbf{1.00}&\underline{.999}&\textbf{1.00}&.959&\underline{.999}&.945&.998&.969&.997&.926&.993\\
\quad SA-1B&.807&\textbf{1.00}&.806&\textbf{1.00}&.806&\textbf{1.00}&.807&.998&.807&\textbf{1.00}&.806&.998&.806&\underline{.997}\\
B-Free&.985&\textbf{1.00}&.983&\textbf{1.00}&.983&\textbf{1.000}&.960&.990&.967&.994&.978&.998&.926&.957\\
DDA&.912&.998&.909&.991&.912&\underline{.998}&.904&.987&.904&.985&.909&.995&.901&.985\\
\quad SA-1B&.964&\underline{.999}&.960&.996&.961&\underline{.998}&.951&.993&.957&.995&.961&.998&.925&.977\\
PROBE&.993&\textbf{1.00}&.993&\textbf{1.00}&.993&\textbf{1.00}&\underline{.987}&\underline{.999}&\underline{.991}&\textbf{1.000}&.989&\underline{.999}&.951&.987\\
DEAR-r&.959&\textbf{1.00}&.959&.998&.959&\textbf{1.00}&.959&\textbf{1.00}&.959&\textbf{1.00}&.958&\textbf{1.000}&.953&.996\\
GenSign&.858&.964&.858&.987&.856&.967&.857&.969&.855&.964&.857&.973&.857&.965\\
\midrule
\textbf{Ours}&.988&\textbf{1.00}&.984&\underline{.999}&.988&\textbf{1.00}&.984&\underline{.999}&.983&.998&.986&\textbf{1.000}&\textbf{.983}&\textbf{.998}\\
\bottomrule
\end{tabular*}
\vspace{2pt}
\begin{tabular*}{\textwidth}{@{\extracolsep{\fill}}l*{7}{cc}@{}}
\toprule
\multicolumn{1}{l}{\textbf{newT2I}}&\multicolumn{2}{c}{\textbf{CogView4}}&\multicolumn{2}{c}{\textbf{FLUX.2}}&\multicolumn{2}{c}{\textbf{Krea}}&\multicolumn{2}{c}{\textbf{Qwen}}&\multicolumn{2}{c}{\textbf{Sana}}&\multicolumn{2}{c}{\textbf{Z-Image}}&\multicolumn{2}{c}{\textbf{Mean}}\\
\cmidrule(lr){2-3}\cmidrule(lr){4-5}\cmidrule(lr){6-7}\cmidrule(lr){8-9}\cmidrule(lr){10-11}\cmidrule(lr){12-13}\cmidrule(lr){14-15}
{\textbf{Method}}&bAcc&AUROC&bAcc&AUROC&bAcc&AUROC&bAcc&AUROC&bAcc&AUROC&bAcc&AUROC&bAcc&AUROC\\
\midrule
AlignedForensics&.639&.884&.603&.859&.532&.806&.676&.881&.949&.985&.523&.857&.654&.879\\
\quad SA-1B&.678&.953&.841&.972&.721&\underline{.972}&.707&.959&.971&.997&.529&.883&.741&\underline{.956}\\
Stay-Positive&.555&.910&.532&.925&.517&.930&.606&.927&.966&\underline{.998}&.563&.921&.623&.935\\
\quad SA-1B&.724&.836&.810&\textbf{.995}&\underline{.809}&\textbf{.990}&.795&.951&.808&.991&.807&.956&.792&.953\\
B-Free&.792&.889&.579&.622&.525&.539&.844&.929&\underline{.982}&\textbf{1.00}&.627&.699&.725&.780\\
DDA&.868&.950&.868&.943&.482&.422&.858&.941&.913&.997&.727&.817&.786&.845\\
\quad SA-1B&\underline{.930}&\textbf{.981}&.836&.928&.483&.485&\underline{.911}&.974&.957&\textbf{1.000}&.617&.770&.789&.856\\
PROBE&.853&.966&.742&.897&.625&.834&\underline{.911}&.982&\textbf{.989}&\textbf{1.00}&.825&.962&.824&.940\\
DEAR-r&.757&.860&\textbf{.927}&\underline{.974}&.792&.914&.838&.886&.958&.997&\underline{.874}&.950&\underline{.858}&.930\\
GenSign&.848&.922&.811&.886&\textbf{.859}&\underline{.972}&.862&\underline{.983}&.859&.978&.862&\underline{.974}&.850&.952\\
\midrule
\textbf{Ours}&\textbf{.951}&\underline{.980}&\underline{.912}&.961&.806&.878&\textbf{.978}&\textbf{.996}&.960&.989&\textbf{.939}&\textbf{.986}&\textbf{.924}&\textbf{.965}\\
\bottomrule
\end{tabular*}
\vspace{2pt}
\begin{tabular*}{\textwidth}{@{\extracolsep{\fill}}l*{4}{cc}@{}}
\toprule
\multicolumn{1}{l}{\textbf{GenImage}}&\multicolumn{2}{c}{\textbf{ADM}}&\multicolumn{2}{c}{\textbf{BigGAN}}&\multicolumn{2}{c}{\textbf{GLIDE}}&\multicolumn{2}{c}{\textbf{MJ}}\\
\cmidrule(lr){2-3}\cmidrule(lr){4-5}\cmidrule(lr){6-7}\cmidrule(lr){8-9}
{\textbf{Method}}&bAcc&AUROC&bAcc&AUROC&bAcc&AUROC&bAcc&AUROC\\
\midrule
AlignedForensics&.522&.731&.524&.497&.630&.751&.967&.995\\
\quad SA-1B&.553&.576&.560&.605&.684&.849&\underline{.985}&\textbf{.999}\\
Stay-Positive&.517&.850&.556&.722&.595&.862&.981&\textbf{.999}\\
\quad SA-1B&.541&.600&.554&.678&.568&.714&.621&.956\\
B-Free&.701&.864&.688&.957&.739&.905&.939&.985\\
DDA&\textbf{.835}&\underline{.965}&.672&.952&.818&.967&.954&.994\\
\quad SA-1B&\underline{.832}&.943&\underline{.865}&.952&\textbf{.898}&.965&.933&.980\\
PROBE&.730&.954&.723&\underline{.972}&.763&\textbf{.987}&\textbf{.988}&\textbf{.999}\\
DEAR-r&.632&.877&.594&.746&.683&.860&.959&.989\\
GenSign&.809&\textbf{.970}&\textbf{.985}&\textbf{.996}&\underline{.864}&\underline{.972}&.979&.997\\
\midrule
\textbf{Ours}&.709&.881&.549&.818&.799&.951&.973&\underline{.998}\\
\bottomrule
\end{tabular*}
\end{table*}

\begin{table*}[p]
\centering
\caption{Table~\ref{tab:sa1b_full}, continued.}\label{tab:sa1b_full2}
\fontsize{7.2}{8.2}\selectfont
\setlength{\tabcolsep}{0.30pt}
\renewcommand{\arraystretch}{1.00}
\begin{tabular*}{\textwidth}{@{\extracolsep{\fill}}l*{5}{cc}@{}}
\toprule
\multicolumn{1}{l}{\textbf{GenImage (cont.)}}&\multicolumn{2}{c}{\textbf{SD 1.4}}&\multicolumn{2}{c}{\textbf{SD 1.5}}&\multicolumn{2}{c}{\textbf{VQDM}}&\multicolumn{2}{c}{\textbf{Wukong}}&\multicolumn{2}{c}{\textbf{Mean}}\\
\cmidrule(lr){2-3}\cmidrule(lr){4-5}\cmidrule(lr){6-7}\cmidrule(lr){8-9}\cmidrule(lr){10-11}
{\textbf{Method}}&bAcc&AUROC&bAcc&AUROC&bAcc&AUROC&bAcc&AUROC&bAcc&AUROC\\
\midrule
AlignedForensics&.996&\textbf{1.00}&\underline{.998}&\textbf{1.00}&.654&.922&\textbf{1.00}&\textbf{1.00}&.786&.862\\
\quad SA-1B&\underline{.997}&\textbf{1.00}&.992&\textbf{1.00}&.715&.893&.993&\textbf{1.00}&.810&.865\\
Stay-Positive&\textbf{.998}&\textbf{1.00}&\textbf{1.00}&\textbf{1.00}&.835&.988&\underline{.999}&\textbf{1.00}&.810&.928\\
\quad SA-1B&.648&\textbf{1.00}&.655&\textbf{1.00}&.632&.887&.624&\textbf{1.00}&.605&.854\\
B-Free&.986&\underline{.999}&.985&\underline{.999}&.846&.963&.995&\textbf{1.00}&.860&.959\\
DDA&.981&\underline{.999}&.986&.998&.626&.897&.986&\textbf{1.00}&.857&.972\\
\quad SA-1B&.955&.993&.967&.996&.736&.910&.966&\underline{.998}&\underline{.894}&.967\\
PROBE&.995&\textbf{1.00}&.997&\textbf{1.00}&.931&\textbf{.996}&.997&\textbf{1.00}&.890&\underline{.988}\\
DEAR-r&.993&\underline{.999}&.994&\textbf{1.00}&\underline{.958}&\underline{.995}&.995&\textbf{1.00}&.851&.933\\
GenSign&.984&.997&.990&.998&\textbf{.982}&.994&.988&\underline{.998}&\textbf{.948}&\textbf{.990}\\
\midrule
\textbf{Ours}&.974&.996&.968&.994&.890&.967&.978&.997&.855&.950\\
\bottomrule
\end{tabular*}
\vspace{2pt}
\begin{tabular*}{\textwidth}{@{\extracolsep{\fill}}l*{5}{cc}@{}}
\toprule
\multicolumn{1}{l}{\textbf{Synthbuster}}&\multicolumn{2}{c}{\textbf{DALL-E 2}}&\multicolumn{2}{c}{\textbf{DALL-E 3}}&\multicolumn{2}{c}{\textbf{Firefly}}&\multicolumn{2}{c}{\textbf{GLIDE}}&\multicolumn{2}{c}{\textbf{MJ v5}}\\
\cmidrule(lr){2-3}\cmidrule(lr){4-5}\cmidrule(lr){6-7}\cmidrule(lr){8-9}\cmidrule(lr){10-11}
{\textbf{Method}}&bAcc&AUROC&bAcc&AUROC&bAcc&AUROC&bAcc&AUROC&bAcc&AUROC\\
\midrule
AlignedForensics&.488&.533&.482&.200&.486&.475&.570&.669&.982&\textbf{1.00}\\
\quad SA-1B&.454&.461&.429&.235&.437&.257&.632&.763&.929&.998\\
Stay-Positive&.500&.181&.500&.414&.561&.915&.550&.780&\textbf{1.00}&\textbf{1.00}\\
\quad SA-1B&.467&.324&.410&.248&.438&.257&.501&.620&.535&.998\\
B-Free&\textbf{.949}&\textbf{.998}&\underline{.983}&\textbf{1.00}&\underline{.997}&\textbf{1.00}&\underline{.878}&\textbf{.992}&.997&\textbf{1.00}\\
DDA&.855&.937&.897&.969&.916&\underline{.983}&.782&.871&.934&.998\\
\quad SA-1B&\underline{.927}&.979&.938&\underline{.980}&.939&\underline{.983}&\textbf{.932}&\underline{.979}&.974&\underline{.999}\\
PROBE&.924&\underline{.996}&\textbf{.996}&\textbf{1.00}&\textbf{.999}&\textbf{1.00}&.835&.963&\underline{.999}&\textbf{1.00}\\
DEAR-r&.437&.286&.396&.137&.578&.681&.593&.623&.894&.995\\
GenSign&.507&.553&.449&.315&.487&.580&.468&.544&.530&.717\\
\midrule
\textbf{Ours}&.734&.928&.610&.853&.622&.888&.793&.941&.981&\textbf{1.00}\\
\bottomrule
\end{tabular*}
\vspace{2pt}
\begin{tabular*}{\textwidth}{@{\extracolsep{\fill}}l*{5}{cc}@{}}
\toprule
\multicolumn{1}{l}{\textbf{Synthbuster (cont.)}}&\multicolumn{2}{c}{\textbf{SD 1.3}}&\multicolumn{2}{c}{\textbf{SD 1.4}}&\multicolumn{2}{c}{\textbf{SD 2}}&\multicolumn{2}{c}{\textbf{SDXL}}&\multicolumn{2}{c}{\textbf{Mean}}\\
\cmidrule(lr){2-3}\cmidrule(lr){4-5}\cmidrule(lr){6-7}\cmidrule(lr){8-9}\cmidrule(lr){10-11}
{\textbf{Method}}&bAcc&AUROC&bAcc&AUROC&bAcc&AUROC&bAcc&AUROC&bAcc&AUROC\\
\midrule
AlignedForensics&.981&\underline{.999}&.982&\textbf{1.00}&.978&.997&.974&.997&.769&.763\\
\quad SA-1B&.929&\textbf{1.00}&.929&\textbf{1.00}&.927&.997&.926&.994&.732&.745\\
Stay-Positive&\textbf{1.00}&\textbf{1.00}&\textbf{1.00}&\textbf{1.00}&\underline{.997}&.998&.993&.997&.789&.809\\
\quad SA-1B&.535&\textbf{1.00}&.535&\textbf{1.00}&.534&.996&.535&.994&.499&.715\\
B-Free&\underline{.999}&\textbf{1.00}&.997&\textbf{1.00}&\underline{.997}&\textbf{1.00}&\textbf{.999}&\textbf{1.00}&\textbf{.977}&\textbf{.999}\\
DDA&.929&.992&.926&.992&.932&.995&.934&.998&.901&.971\\
\quad SA-1B&.969&.997&.966&\underline{.995}&.975&\underline{.999}&.975&\textbf{1.00}&.955&.990\\
PROBE&\underline{.999}&\textbf{1.00}&\underline{.999}&\textbf{1.00}&\textbf{.999}&\textbf{1.00}&\underline{.998}&\textbf{1.00}&\underline{.972}&\underline{.995}\\
DEAR-r&.894&.976&.894&.976&.891&.974&.892&.996&.719&.738\\
GenSign&.531&.907&.531&.907&.531&.832&.531&.795&.507&.683\\
\midrule
\textbf{Ours}&.960&.995&.959&.994&.980&\textbf{1.00}&.978&\underline{.999}&.846&.955\\
\bottomrule
\end{tabular*}
\vspace{2pt}
\begin{tabular*}{\textwidth}{@{\extracolsep{\fill}}l*{7}{cc}@{}}
\toprule
\multicolumn{1}{l}{\textbf{AF-o}}&\multicolumn{2}{c}{\textbf{Kandinsky}}&\multicolumn{2}{c}{\textbf{LCM}}&\multicolumn{2}{c}{\textbf{MJ}}&\multicolumn{2}{c}{\textbf{PixArt}}&\multicolumn{2}{c}{\textbf{Playground}}&\multicolumn{2}{c}{\textbf{SD}}&\multicolumn{2}{c}{\textbf{Mean}}\\
\cmidrule(lr){2-3}\cmidrule(lr){4-5}\cmidrule(lr){6-7}\cmidrule(lr){8-9}\cmidrule(lr){10-11}\cmidrule(lr){12-13}\cmidrule(lr){14-15}
{\textbf{Method}}&bAcc&AUROC&bAcc&AUROC&bAcc&AUROC&bAcc&AUROC&bAcc&AUROC&bAcc&AUROC&bAcc&AUROC\\
\midrule
AlignedForensics&\textbf{.999}&\textbf{1.00}&\underline{.999}&\textbf{1.00}&\textbf{.997}&\textbf{1.00}&\textbf{1.00}&\textbf{1.00}&\textbf{1.00}&\textbf{1.00}&\textbf{1.00}&\textbf{1.00}&\textbf{.999}&\textbf{1.00}\\
\quad SA-1B&\underline{.996}&\textbf{1.00}&.996&\textbf{1.00}&.995&\textbf{1.00}&\underline{.996}&\textbf{1.00}&\underline{.996}&\textbf{1.00}&\underline{.996}&\textbf{1.00}&\underline{.996}&\textbf{1.00}\\
Stay-Positive&\textbf{.999}&\textbf{1.00}&\textbf{1.00}&\textbf{1.00}&\underline{.996}&\textbf{1.00}&\textbf{1.00}&\textbf{1.00}&\textbf{1.00}&\textbf{1.00}&\textbf{1.00}&\textbf{1.00}&\textbf{.999}&\textbf{1.00}\\
\quad SA-1B&.694&\textbf{1.00}&.694&\textbf{1.00}&.690&.983&.694&\textbf{1.00}&.694&\textbf{1.00}&.694&\textbf{1.00}&.693&.997\\
B-Free&.955&\underline{.999}&.958&\underline{.999}&.958&\underline{.999}&.958&\textbf{1.00}&.958&\textbf{1.00}&.958&\textbf{1.00}&.958&\underline{.999}\\
DDA&.908&.997&.909&.998&.906&.992&.909&\underline{.999}&.909&\underline{.999}&.899&.979&.907&.994\\
\quad SA-1B&.815&.989&.817&.988&.814&.976&.817&.997&.817&.994&.760&.869&.807&.969\\
PROBE&.958&.997&.958&\textbf{1.00}&.952&.994&.958&\textbf{1.00}&.958&\textbf{1.00}&.955&\underline{.998}&.956&.998\\
DEAR-r&.991&\textbf{1.00}&.991&\textbf{1.00}&.989&\textbf{1.00}&.991&\textbf{1.00}&.991&\textbf{1.00}&.991&\textbf{1.00}&.991&\textbf{1.00}\\
GenSign&.922&\underline{.999}&.922&.997&.912&.979&.920&.990&.916&.983&.922&\textbf{1.000}&.919&.991\\
\midrule
\textbf{Ours}&.952&.985&.979&\textbf{1.00}&.973&.998&.979&\textbf{1.00}&.978&\underline{.999}&.968&.997&.972&.996\\
\bottomrule
\end{tabular*}
\end{table*}

\begin{table*}[p]
\centering
\caption{Table~\ref{tab:sa1b_full}, continued.}\label{tab:sa1b_full3}
\fontsize{7.2}{8.2}\selectfont
\setlength{\tabcolsep}{0.30pt}
\renewcommand{\arraystretch}{1.00}
\begin{tabular*}{\textwidth}{@{\extracolsep{\fill}}l*{7}{cc}@{}}
\toprule
\multicolumn{1}{l}{\textbf{AF-p}}&\multicolumn{2}{c}{\textbf{Kandinsky}}&\multicolumn{2}{c}{\textbf{LCM}}&\multicolumn{2}{c}{\textbf{MJ}}&\multicolumn{2}{c}{\textbf{PixArt}}&\multicolumn{2}{c}{\textbf{Playground}}&\multicolumn{2}{c}{\textbf{SD}}&\multicolumn{2}{c}{\textbf{Mean}}\\
\cmidrule(lr){2-3}\cmidrule(lr){4-5}\cmidrule(lr){6-7}\cmidrule(lr){8-9}\cmidrule(lr){10-11}\cmidrule(lr){12-13}\cmidrule(lr){14-15}
{\textbf{Method}}&bAcc&AUROC&bAcc&AUROC&bAcc&AUROC&bAcc&AUROC&bAcc&AUROC&bAcc&AUROC&bAcc&AUROC\\
\midrule
AlignedForensics&.897&.971&\textbf{.966}&.994&\underline{.873}&\underline{.941}&\underline{.908}&.932&.876&.930&\textbf{.967}&\textbf{.995}&\underline{.914}&.961\\
\quad SA-1B&.707&.928&.726&.883&.759&.891&.854&.828&.697&.795&.801&.940&.757&.878\\
Stay-Positive&.845&.956&.934&.982&.792&.885&.898&.960&.809&.934&.933&.985&.868&.950\\
\quad SA-1B&.591&.707&.675&.868&.564&.663&.693&.921&.674&.841&.619&.762&.636&.794\\
B-Free&\underline{.913}&\textbf{.992}&.894&.970&.853&.921&.859&.939&.878&.956&.838&.902&.873&.947\\
DDA&.849&.966&.845&.965&.794&.894&.796&.906&.847&.972&.690&.788&.803&.915\\
\quad SA-1B&.825&.949&.805&.932&.747&.843&.778&.906&.811&.952&.536&.573&.750&.859\\
PROBE&.905&\underline{.985}&.912&\textbf{.998}&.838&.912&.892&\textbf{.976}&\underline{.908}&\textbf{.991}&.892&.973&.891&\underline{.972}\\
DEAR-r&\textbf{.936}&.984&\underline{.953}&\underline{.996}&\textbf{.897}&\textbf{.947}&\textbf{.913}&\underline{.962}&.905&.962&\underline{.951}&\underline{.994}&\textbf{.926}&\textbf{.974}\\
GenSign&.524&.531&.448&.440&.449&.444&.516&.552&.433&.441&.518&.526&.481&.489\\
\midrule
\textbf{Ours}&.788&.873&.927&.988&.824&.906&.891&.942&\textbf{.923}&\underline{.978}&.821&.905&.862&.932\\
\bottomrule
\end{tabular*}
\vspace{2pt}
\begin{tabular*}{\textwidth}{@{\extracolsep{\fill}}l*{8}{cc}@{}}
\toprule
\multicolumn{1}{l}{\textbf{GAN}}&\multicolumn{2}{c}{\textbf{BigGAN}}&\multicolumn{2}{c}{\textbf{CycleGAN}}&\multicolumn{2}{c}{\textbf{GauGAN}}&\multicolumn{2}{c}{\textbf{ProGAN}}&\multicolumn{2}{c}{\textbf{StarGAN}}&\multicolumn{2}{c}{\textbf{StyleGAN}}&\multicolumn{2}{c}{\textbf{StyleGAN2}}&\multicolumn{2}{c}{\textbf{Mean}}\\
\cmidrule(lr){2-3}\cmidrule(lr){4-5}\cmidrule(lr){6-7}\cmidrule(lr){8-9}\cmidrule(lr){10-11}\cmidrule(lr){12-13}\cmidrule(lr){14-15}\cmidrule(lr){16-17}
{\textbf{Method}}&bAcc&AUROC&bAcc&AUROC&bAcc&AUROC&bAcc&AUROC&bAcc&AUROC&bAcc&AUROC&bAcc&AUROC&bAcc&AUROC\\
\midrule
AlignedForensics&.513&.376&.487&.296&.507&.431&.528&.846&.520&.794&.554&.620&.500&.866&.516&.604\\
\quad SA-1B&.497&.291&.472&.131&.502&.344&.541&.672&.501&.274&.503&.618&.502&.520&.503&.407\\
Stay-Positive&.534&.579&.536&.684&.509&.542&.547&.917&.824&.931&.636&.759&.500&.809&.584&.746\\
\quad SA-1B&.401&.367&.399&.345&.427&.409&.692&.812&.636&.696&.694&.799&.658&.737&.558&.595\\
B-Free&\underline{.927}&\underline{.987}&.810&\underline{.931}&\textbf{.962}&.987&\textbf{.949}&\underline{.988}&.840&.919&.784&.902&.772&.930&.863&.949\\
DDA&.843&.944&.701&.866&.909&.972&.902&.984&.659&.720&.874&.949&.848&.941&.819&.911\\
\quad SA-1B&.925&.975&\underline{.819}&.912&.929&\underline{.988}&.810&\textbf{.991}&\underline{.864}&\underline{.940}&\underline{.883}&\underline{.960}&\underline{.851}&.976&\underline{.869}&\underline{.963}\\
PROBE&.846&.983&.681&.919&.910&\textbf{.998}&.929&.987&.569&.618&\textbf{.952}&\textbf{.989}&.829&\underline{.978}&.817&.925\\
DEAR-r&.569&.549&.534&.591&.539&.486&.631&.936&.648&.930&.521&.582&.505&.822&.564&.699\\
GenSign&\textbf{.970}&\textbf{.998}&\textbf{.992}&\textbf{.998}&\underline{.933}&.987&\underline{.945}&.978&\textbf{1.000}&\textbf{1.000}&.764&.854&\textbf{.947}&\textbf{.992}&\textbf{.936}&\textbf{.972}\\
\midrule
\textbf{Ours}&.681&.901&.616&.731&.540&.674&.779&.908&.696&.809&.801&.910&.706&.811&.688&.821\\
\bottomrule
\end{tabular*}
\vspace{2pt}
\begin{tabular*}{\textwidth}{@{\extracolsep{\fill}}l*{6}{cc}@{}}
\toprule
\multicolumn{1}{l}{\textbf{Reconstructions}}&\multicolumn{2}{c}{\textbf{CogView4}}&\multicolumn{2}{c}{\textbf{Emu3 (VQ)}}&\multicolumn{2}{c}{\textbf{FLUX.1}}&\multicolumn{2}{c}{\textbf{FLUX.2}}&\multicolumn{2}{c}{\textbf{VQ-16}}&\multicolumn{2}{c}{\textbf{VQ-8}}\\
\cmidrule(lr){2-3}\cmidrule(lr){4-5}\cmidrule(lr){6-7}\cmidrule(lr){8-9}\cmidrule(lr){10-11}\cmidrule(lr){12-13}
{\textbf{Method}}&bAcc&AUROC&bAcc&AUROC&bAcc&AUROC&bAcc&AUROC&bAcc&AUROC&bAcc&AUROC\\
\midrule
AlignedForensics&.501&.505&.791&.924&.545&.792&.515&.603&.960&.990&\underline{.993}&.998\\
\quad SA-1B&.518&.557&.881&\underline{.989}&.506&.681&.532&.681&.955&.996&\textbf{.995}&.998\\
Stay-Positive&.495&.564&\textbf{.959}&.988&.545&.738&.499&.622&\textbf{.988}&\textbf{1.00}&.987&.998\\
\quad SA-1B&.670&.737&.828&\textbf{.994}&.685&.740&.705&.795&.830&.998&.830&\underline{.999}\\
B-Free&.574&.664&.845&.940&.586&.696&.560&.650&.942&.989&.944&.989\\
DDA&.775&.860&.832&.919&.742&.821&.738&.815&.885&.977&.897&.993\\
\quad SA-1B&\underline{.865}&.943&.908&.971&.706&.844&.731&.862&.957&.991&.973&\underline{.999}\\
PROBE&.671&.837&.913&.977&.683&.851&.566&.690&.963&.996&.964&.997\\
DEAR-r&.611&.660&.898&.980&.700&.762&.613&.649&.909&.998&.908&\underline{.999}\\
GenSign&.848&\underline{.949}&.854&.975&\underline{.833}&\underline{.922}&\underline{.852}&\underline{.949}&.854&.974&.851&.969\\
\midrule
\textbf{Ours}&\textbf{.973}&\textbf{.995}&\underline{.930}&.981&\textbf{.932}&\textbf{.985}&\textbf{.950}&\textbf{.984}&\underline{.980}&\underline{.999}&.987&\textbf{1.00}\\
\bottomrule
\end{tabular*}
\vspace{2pt}
\begin{tabular*}{\textwidth}{@{\extracolsep{\fill}}l*{7}{cc}@{}}
\toprule
\multicolumn{1}{l}{\textbf{Reconstructions (cont.)}}&\multicolumn{2}{c}{\textbf{Qwen}}&\multicolumn{2}{c}{\textbf{DC-AE}}&\multicolumn{2}{c}{\textbf{SD 1.4}}&\multicolumn{2}{c}{\textbf{SD 2.1}}&\multicolumn{2}{c}{\textbf{SDXL}}&\multicolumn{2}{c}{\textbf{Real-ESRGAN $4\times$}}&\multicolumn{2}{c}{\textbf{Mean}}\\
\cmidrule(lr){2-3}\cmidrule(lr){4-5}\cmidrule(lr){6-7}\cmidrule(lr){8-9}\cmidrule(lr){10-11}\cmidrule(lr){12-13}\cmidrule(lr){14-15}
{\textbf{Method}}&bAcc&AUROC&bAcc&AUROC&bAcc&AUROC&bAcc&AUROC&bAcc&AUROC&bAcc&AUROC&bAcc&AUROC\\
\midrule
AlignedForensics&.592&.845&.892&.966&\underline{.995}&\textbf{1.00}&\textbf{.994}&.998&.975&.994&.565&.668&.776&.857\\
\quad SA-1B&.554&.791&.902&.984&\textbf{.996}&\textbf{1.00}&\underline{.993}&.998&\textbf{.990}&\underline{.998}&.820&.983&.804&.888\\
Stay-Positive&.557&.827&\textbf{.977}&.992&.989&\textbf{1.00}&.988&.998&.980&.994&.721&.885&.807&.884\\
\quad SA-1B&.789&.910&.826&\underline{.994}&.831&\textbf{1.00}&.831&\underline{.999}&.829&.997&.830&\underline{.996}&.790&.930\\
B-Free&.635&.741&.932&.983&.949&.992&.948&.990&.911&.974&.957&\textbf{.998}&.815&.884\\
DDA&.828&.921&.887&.981&.894&.990&.898&.995&.886&.980&.892&.989&.846&.937\\
\quad SA-1B&\underline{.876}&.956&.970&\textbf{.997}&.970&.997&.974&.998&.963&.996&\textbf{.970}&\textbf{.998}&\underline{.905}&.963\\
PROBE&.761&.900&.960&\textbf{.997}&.969&.998&.968&\underline{.999}&.965&.997&\underline{.967}&\textbf{.998}&.862&.937\\
DEAR-r&.835&.892&.904&.990&.909&.987&.909&.995&.906&.993&.746&.801&.821&.892\\
GenSign&.854&\underline{.978}&.854&.976&.854&.984&.853&.968&.853&.963&.854&.971&.851&\underline{.965}\\
\midrule
\textbf{Ours}&\textbf{.981}&\textbf{.998}&\underline{.971}&\underline{.994}&.983&\underline{.999}&.987&\textbf{1.00}&\underline{.985}&\textbf{1.00}&.862&.945&\textbf{.960}&\textbf{.990}\\
\bottomrule
\end{tabular*}
\end{table*}

\paragraph{Frozen probes by block.}
Table~\ref{tab:probe_layers} gives the linear probes at every block that we read, with the original and the resampled patch. The probes are trained on 3{,}000 SA-1B photographs and the SD 2.1 reconstructions of these photographs at a $224$ input, without augmentation, and scored on the eleven recent sets and the other 56 sets at threshold 0.5; an evaluation image smaller than the crop is upscaled to the crop, as in the main evaluation (Appendix~\ref{app:protocol}). The resampled patch raises the balanced accuracy on the recent sets at every block of DINOv2 and CLIP and at the intermediate blocks of SigLIP2; on the other 56 sets the change is smaller and is negative at the last two blocks of CLIP. In every backbone the best intermediate block is more accurate than the last block.

\begin{table}[h]\centering\small
\caption{Linear probes on frozen backbones by block, original against resampled patch. Recent 11: bAcc at 0.5 and AUROC averaged over the eleven recent sets, FPR on the real photographs of these sets. Other 56: bAcc averaged over all 56 other sets; images smaller than 224 pixels are upscaled to 224 before the crop, as in the main evaluation. One probe trained on all training pairs per cell; Figure~\ref{fig:patch}c gives the mean over three bootstrap resamples.}
\label{tab:probe_layers}
\setlength{\tabcolsep}{4pt}
\begin{tabular}{l l cccc cccc}
\toprule
& & \multicolumn{4}{c}{Original patch} & \multicolumn{4}{c}{Resampled patch} \\
\cmidrule(lr){3-6}\cmidrule(lr){7-10}
& & \multicolumn{3}{c}{Recent 11} & Other 56 & \multicolumn{3}{c}{Recent 11} & Other 56 \\
\cmidrule(lr){3-5}\cmidrule(lr){6-6}\cmidrule(lr){7-9}\cmidrule(lr){10-10}
Backbone & Block & bAcc & AUROC & FPR & bAcc & bAcc & AUROC & FPR & bAcc \\
\midrule
DINOv2 ViT-B/14 & 3 & .642 & .693 & .229 & .631 & .771 & .843 & .093 & .727 \\
 & 6 & .753 & .837 & .124 & .720 & .791 & .883 & .110 & .728 \\
 & 9 & .676 & .762 & .178 & .705 & .728 & .806 & .144 & .740 \\
 & 12 (last) & .555 & .576 & .299 & .648 & .609 & .646 & .297 & .677 \\
\midrule
CLIP ViT-L/14 & 6 & .794 & .882 & .042 & .755 & .928 & .991 & .007 & .828 \\
 & 12 & .922 & .990 & .021 & .809 & .974 & .998 & .011 & .832 \\
 & 18 & .903 & .983 & .030 & .812 & .960 & .993 & .038 & .791 \\
 & 24 (last) & .811 & .912 & .095 & .757 & .859 & .929 & .134 & .722 \\
\midrule
SigLIP2 ViT-B/16 & 3 & .738 & .814 & .134 & .682 & .873 & .945 & .055 & .783 \\
 & 6 & .720 & .788 & .192 & .689 & .792 & .875 & .130 & .717 \\
 & 9 & .635 & .684 & .304 & .634 & .695 & .758 & .284 & .640 \\
 & 12 (last) & .698 & .761 & .252 & .620 & .682 & .747 & .294 & .644 \\
\bottomrule
\end{tabular}
\end{table}

\paragraph{Tables behind Figure~\ref{fig:patch}.}
\looseness=-1 Table~\ref{tab:ksize} gives the filter-size search, Table~\ref{tab:probe_layers} the frozen probes of the three backbones at every block, and Table~\ref{tab:input} the two inputs of our detector that share the same $32\times32$ token grid. Table~\ref{tab:ftladder_full} reports the fine-tuned models of Table~\ref{tab:ftladder} with threshold-free metrics and on the other 56 sets; half the pretrained size is also best on the other 56 sets for all three backbones.

\begin{table}[h]\centering\small
\caption{Filter-size search on frozen backbones. Linear probes at every block that we read, $224$ crop, bAcc at 0.5 on the eleven recent sets (protocol of the main evaluation: images smaller than the crop are upscaled). The pretrained filter is 14 px for DINOv2 and CLIP and 16 px for SigLIP2; bold marks half the pretrained size. Last row: agreement of the resampled DINOv2-B bank with the pretrained tokens (Appendix~\ref{app:results}, measurements). One probe trained on all training pairs per cell; Figure~\ref{fig:patch}a gives the mean over three bootstrap resamples at the best block.}
\label{tab:ksize}
\setlength{\tabcolsep}{4pt}
\begin{tabular}{l l ccccccccc}
\toprule
Backbone & Block & 4 & 5 & 6 & 7 & 8 & 10 & 12 & 14 & 16 \\
\midrule
DINOv2 ViT-B/14 & 3 & .492 & .538 & .563 & \textbf{.771} & .627 & .679 & .680 & .645 & -- \\
 & 6 & .486 & .519 & .577 & .790 & .672 & .719 & \textbf{.788} & .752 & -- \\
 & 9 & .481 & .516 & .557 & \textbf{.729} & .637 & .663 & .689 & .676 & -- \\
 & 12 (last) & .490 & .486 & .507 & \textbf{.610} & .530 & .581 & .579 & .556 & -- \\
\midrule
CLIP ViT-L/14 & 6 & .644 & .672 & .705 & \textbf{.928} & .790 & .918 & .801 & .794 & -- \\
 & 12 & .613 & .599 & .637 & \textbf{.974} & .717 & .916 & .886 & .922 & -- \\
 & 18 & .551 & .572 & .584 & \textbf{.960} & .592 & .852 & .886 & .902 & -- \\
 & 24 (last) & .528 & .541 & .549 & \textbf{.858} & .566 & .745 & .798 & .812 & -- \\
\midrule
SigLIP2 ViT-B/16 & 3 & .519 & .519 & .553 & .589 & \textbf{.873} & .686 & .787 & .744 & .739 \\
 & 6 & .498 & .504 & .526 & .551 & \textbf{.792} & .659 & .702 & .686 & .720 \\
 & 9 & .461 & .460 & .474 & .511 & \textbf{.695} & .599 & .643 & .657 & .635 \\
 & 12 (last) & .461 & .491 & .486 & .509 & .682 & .598 & .650 & \textbf{.704} & .697 \\
\midrule
Token agreement, DINOv2-B & & .13 & .18 & .28 & \textbf{.87} & .51 & .89 & .98 & 1.00 & -- \\
\bottomrule
\end{tabular}
\end{table}

\begin{table}[h]\centering\small
\caption{Fine-tuning at five patch sizes (Table~\ref{tab:ftladder}), all metrics. Standard recipe (no residual scaling, one pass), three seeds per cell, mean $\pm$ standard deviation over seeds. Recent 11: bAcc at 0.5, AUROC, TPR at the threshold that gives 1\% FPR on the reals of each set, and FPR at 0.5; other 56: bAcc at 0.5 and AUROC. $^{*}$Pretrained size; bold: half the pretrained size.}
\label{tab:ftladder_full}
\setlength{\tabcolsep}{4pt}
\begin{tabular}{l l cccc cc}
\toprule
& & \multicolumn{4}{c}{Recent 11} & \multicolumn{2}{c}{Other 56} \\
\cmidrule(lr){3-6}\cmidrule(lr){7-8}
Backbone & Patch (px) & bAcc & AUROC & TPR@1\% & FPR & bAcc & AUROC \\
\midrule
DINOv2-B & 7 & \textbf{.921}$\pm$.005 & .982$\pm$.004 & .862$\pm$.006 & .004 & .824$\pm$.002 & .917 \\
 & 8 & .801$\pm$.004 & .938$\pm$.002 & .601$\pm$.001 & .012 & .775$\pm$.001 & .859 \\
 & 10 & .844$\pm$.011 & .949$\pm$.004 & .708$\pm$.012 & .008 & .813$\pm$.005 & .896 \\
 & 12 & .865$\pm$.005 & .966$\pm$.001 & .770$\pm$.015 & .003 & .818$\pm$.002 & .910 \\
 & 14$^{*}$ & .828$\pm$.004 & .938$\pm$.006 & .648$\pm$.013 & .012 & .816$\pm$.004 & .905 \\
\midrule
SigLIP2-B & 8 & \textbf{.943}$\pm$.006 & .995$\pm$.001 & .927$\pm$.011 & .003 & .831$\pm$.003 & .898 \\
 & 10 & .775$\pm$.007 & .929$\pm$.003 & .538$\pm$.015 & .015 & .742$\pm$.003 & .843 \\
 & 12 & .893$\pm$.002 & .983$\pm$.005 & .823$\pm$.007 & .003 & .801$\pm$.002 & .876 \\
 & 14 & .858$\pm$.006 & .978$\pm$.007 & .757$\pm$.014 & .005 & .785$\pm$.004 & .878 \\
 & 16$^{*}$ & .850$\pm$.004 & .969$\pm$.003 & .723$\pm$.022 & .007 & .782$\pm$.007 & .862 \\
\midrule
CLIP-B & 8 & \textbf{.980}$\pm$.001 & .999$\pm$.000 & .976$\pm$.004 & .003 & .863$\pm$.005 & .918 \\
 & 10 & .963$\pm$.007 & .996$\pm$.002 & .940$\pm$.012 & .005 & .854$\pm$.005 & .916 \\
 & 12 & .975$\pm$.001 & .998$\pm$.001 & .968$\pm$.003 & .003 & .855$\pm$.002 & .919 \\
 & 14 & .968$\pm$.003 & .997$\pm$.000 & .960$\pm$.002 & .005 & .842$\pm$.006 & .912 \\
 & 16$^{*}$ & .966$\pm$.005 & .997$\pm$.001 & .951$\pm$.013 & .004 & .842$\pm$.004 & .907 \\
\bottomrule
\end{tabular}
\end{table}

\begin{table}[h]\centering\small
\caption{Patch size and input of our detector. The models share every other setting of our method; balanced accuracy at the threshold 0.5.}
\label{tab:input}
\setlength{\tabcolsep}{5pt}
\begin{tabular}{l c ccc c c}
\toprule
& & \multicolumn{3}{c}{Recent 11} & Other 56 & \\
\cmidrule(lr){3-5}
Input and patch & Pixels per token & Mean & Std & Min & Mean & FPR \\
\midrule
$448$ crop, patch 14 & 196 & .834 & .169 & .522 & .871 & .029 \\
$224$ crop, patch 14 & 196 & .837 & .123 & .603 & .849 & .039 \\
$224$ crop, patch 7 (Ours) & 49 & .950 & .053 & .806 & .887 & .026 \\
\bottomrule
\end{tabular}
\end{table}

\paragraph{Choice of the factor, details.}
Two variables shape the curve of Figure~\ref{fig:patch}a. The number of photograph pixels under each token helps at every size: with the filters untouched and the crop resized to the $32\times32$ grid, the DINOv2 probe rises from .730 at 14 pixels to .837 at 4 pixels. Whether the resampled bank still computes the pretrained tokens is not monotone in the size: for DINOv2-B, the cosine between the tokens of the pretrained bank and the tokens of the resampled bank on matched content is .98 at size 12, .89 at size 10, .87 at size 7, .51 at size 8, and below .3 at sizes 6 to 4. Half the pretrained size is the smallest size at which the resampled bank reproduces the pretrained tokens, and among the sizes that keep the bank the half has the fewest pixels under each token. The one exception to the gain at the last block is the attention pooling of SigLIP2, which discards the gain of the intermediate blocks. A frozen CLIP-L backbone with the resampled patch and a linear head reaches .97 on the recent generators, and the same probe is near chance on the post-processed and the high-resolution real photographs (.50 and .48) with a false positive rate of .17 on the other sets, so the patch alone does not make a detector.

\paragraph{Filter-level measurements of Section~\ref{sec:resid}.}
The three measurements use the patch-embedding weights of DINOv2 ViT-B/14 and the weights resampled by Eq.~\ref{eq:equiv}, without any training. (i)~Grating response: for a period $P$ we form 64 gratings $\cos\!\left(2\pi(x\cos\theta+y\sin\theta)/P+\phi\right)$ of unit amplitude with random orientation $\theta$ and phase $\phi$ on a $224\times224$ canvas, apply the bank with its own stride, and report the root mean square of the tokens over channels, positions and gratings. The original bank gives .33, .46, .53, .42, .32, .16 and .08 at periods of 2, 3, 4, 6, 8, 16 and 32 pixels; the resampled bank gives .73, .56, .41, .27, .21, .11 and .06. (ii)~Residual pass-through: on the $224$ centre crop of 400 photographs of the X-AIGD test split, we apply the bank to the normalized photograph $x$ and to the residual $r$ of each autoencoder and report the ratio of the root-mean-square tokens, $\|W\ast r\|/\|W\ast x\|$. Original bank: SD 1.4 .69, SD 2.1 .61, LlamaGen VQ-8 .65, Qwen-Image .39, FLUX.1 .32, CogView4 .27, FLUX.2 .26; resampled bank: .82, .74, .80, .54, .51, .43, .44.
(iii)~Token agreement: for a filter size $k$, the cosine between the tokens of the original bank on a $448$ crop ($32\times32$ tokens) and the tokens of the bank resampled to $k$ on the same crop resized to $32k$ pixels with antialiased bicubic interpolation, averaged over positions and the same 400 photographs (last row of Table~\ref{tab:ksize}).

\paragraph{Correlation of the residuals across autoencoders.}
For the statement of Section~\ref{sec:read} that the residuals of different autoencoders are correlated, we take 400 photographs at a $512$ center crop, reconstruct each with eight autoencoders (SD 2.1, SD 1.4, SDXL, FLUX.1, FLUX.2, CogView4, Qwen-Image and DC-AE), and convert each residual to gray. For each photograph we compute the $8\times8$ correlation matrix of the residual values over all pixels, average the matrices over photographs, and take the eigendecomposition. The first component carries 47.9\% of the variance (second 15.1\%, third 7.9\%) with loadings of .78, .73, .74, .62, .52, .68, .77 and .67, positive for every autoencoder; restricted to flat regions, the first component carries 40.1\% with loadings from .49 to .72, again all positive. The correlation is an observation about the residuals and not a statement about which cue our detector uses for its decision.

\paragraph{Trade-off of a finer patch.}
With 3.5 pixels under each token, measured with the earlier implementation of the same operation in which the input crop was resized to the token grid, the mean on the recent generators rises to .973 and the weakest generator to .906, and the detector rates 31\% of the high-resolution photographs of Synthbuster as fake and misses half of the post-processed fakes of the AlignedForensics set (.884 to .707), so the mean over the other 56 generator sets falls from .890 to .877. The frozen probes show the same trade-off on the other generator sets: from 14 to 3.5 pixels under each token, DINOv2 (block 6) rises on the reconstruction sets (.765 to .898) and falls on Synthbuster (.768 to .670) and on the post-processed AlignedForensics set (.680 to .528), and CLIP follows the same directions (.859 to .918, .666 to .432). The trade-off is a property of the patch size and not of our training.
\paragraph{Resampled patch at inference.} The resampled patch is required at inference as well: with the weights of our detector unchanged and each token covering 14 photograph pixels at inference (the $448$ crop downscaled to $224$ inside the network, so that the $7\times7$ filters read 14 photograph pixels per token on the same $32\times32$ grid), the mean on the recent generators falls from .950 to .782, while the other 56 sets move from .887 to .857. Resampling the fine-tuned $7\times7$ filters back to $14\times14$ instead gives .624, but that also alters the weights. The $448$ crop of Table~\ref{tab:input} is above the standard recipe on the other 56 sets (.871 against .816): the wider view helps where the residual is coarse.

\section{Additional ablations and analyses}
\label{app:ablation}
Every model in this appendix starts from the configuration of our detector (Table~\ref{tab:ladder}, last row) and changes one setting. All models are trained once with the same seed and scored with the protocol of Appendix~\ref{app:protocol}. Differences below .01 in a mean are within the run-to-run variation that we observe and are not interpreted.

\subsection{Design choices}
\label{app:design}
\begin{table}[h]\centering\small
\caption{One setting changed at a time. bAcc at 0.5: mean and minimum over the eleven recent sets, mean over the other 56 sets, the post-processed AlignedForensics set and the GAN sets; FPR on the real images of the recent sets.}
\label{tab:design}
\setlength{\tabcolsep}{4pt}
\resizebox{\linewidth}{!}{\begin{tabular}{l cc c cc c}
\toprule
& \multicolumn{2}{c}{Recent 11} & Other 56 & Post-proc. & GAN & \\
\cmidrule(lr){2-3}\cmidrule(lr){4-4}\cmidrule(lr){5-5}\cmidrule(lr){6-6}
Model & Mean & Min & Mean & Mean & Mean & FPR \\
\midrule
Ours (resampled patch, final class token, two passes, SD 2.1) & .950 & .806 & .887 & .862 & .688 & .026 \\
Third pass added & .950 & .832 & .907 & .851 & .789 & .033 \\
SD 1.4 autoencoder in place of SD 2.1 & .942 & .746 & .894 & .810 & .864 & .015 \\
Mean of the class tokens of blocks 4, 6, 8, 12 in place of the final class token & .953 & .826 & .888 & .866 & .690 & .023 \\
Input upsampled $\times2$ with the original patch in place of the resampled patch & .946 & .789 & .886 & .876 & .692 & .032 \\
\bottomrule
\end{tabular}}
\end{table}

\paragraph{Number of passes.}
A third reconstruction, labeled fake like the first two (the real weight matches the number of fake items: 2 for two passes, 3 for three), raises the mean on the other 56 sets from .887 to .907, the GAN sets from .688 to .789, and the weakest recent set from .806 to .832 (Table~\ref{tab:design}). The same model loses on the post-processed AlignedForensics set (.862 to .851) and rates more real photographs as fake (FPR .026 to .033); under the post-processing of Appendix~\ref{app:robust} the two depths are within .02 of each other in every condition (Table~\ref{tab:robust}). The third pass therefore moves weight toward older generators at the cost of false positives and of the post-processed set. The second pass adds a component that the first does not contain, and the third pass repeats the second: on 200 photographs ($512\times512$ crops) the increment of the second pass, $f_2(x)-f_1(x)$, is orthogonal to the residual of the first (cosine $-.02$) while the increment of the third pass has a cosine of $+.50$ with that of the second and a smaller magnitude (RMS 4.5 against 5.4); the block-wise error maps of consecutive passes overlap (correlation .85 and .90), so every pass writes at the same locations; a reconstruction lies close to a fixed point of its autoencoder, the property that reconstruction-error detectors use with the autoencoder \citep{ricker2024aeroblade} or with a diffusion model \citep{wang2023dire}. Two passes is the smallest depth that contains the new component. A third pass adds a third to the training items per photograph, and the accuracy it adds on older generators comes with the losses above, so we keep two passes. The pattern holds beyond SD 2.1: over 200 photographs, the cosine between the increments of the second and the first pass lies between $-.09$ and $.31$ for ten decoders, and between the third and the second pass between $.33$ and $.84$ for the nine continuous autoencoders; for the VQ-16 tokenizer the third pass adds another new direction (.04). Figure~\ref{fig:decoders}d shows seven of the ten decoders.

\paragraph{Training autoencoder.}
Replacing the SD 2.1 autoencoder by the SD 1.4 autoencoder, the autoencoder that AlignedForensics and Stay-Positive train on, changes the mean on the recent sets from .950 to .942 and on the other 56 sets from .887 to .894. The decrease is concentrated in Krea (.806 to .746) and Z-Image (.939 to .903); FLUX.1, SD~3, SD~3.5L, Qwen, FLUX.2 and Sana change by at most .02. The model trained with SD 1.4 is better on the GAN sets (.688 to .864) and has a lower false positive rate (.026 to .015), and worse on the post-processed set (.862 to .810) and on Synthbuster (.846 to .797). The method therefore does not depend on the SD 2.1 autoencoder; the choice of autoencoder redistributes accuracy across benchmarks.

\paragraph{Pooling and implementation.}
Reading the mean of the class tokens of blocks 4, 6, 8 and 12 \citep{koutlis2024rine} in place of the final class token changes every mean by at most .005 (Table~\ref{tab:design}), so the differences between blocks in the frozen probes of Table~\ref{tab:probe_layers} disappear after fine-tuning. Replacing the resampled patch by a $\times2$ nearest-neighbour upsampling of the input with the original patch, which gives each token the same 49 photograph pixels, changes the recent and other-56 means by at most .004. The four combinations of pooling and implementation lie within .007 of each other on the recent sets (.946 to .953).

\subsection{Range of the residual scaling}
\label{app:beta_range}

\begin{figure}[h!]\centering
\includegraphics[width=\linewidth]{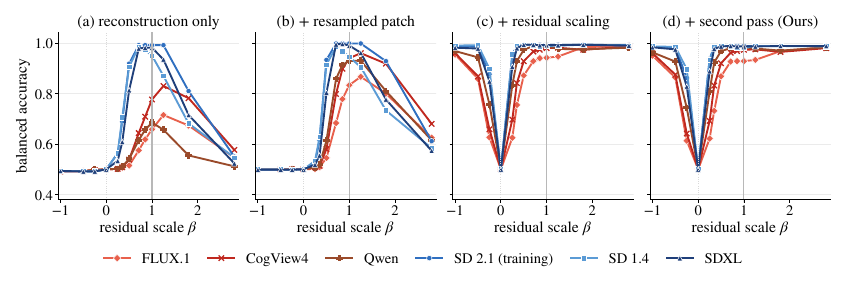}
\caption{Residual Scaling Sweep of the four models of Table~\ref{tab:ladder}: bAcc at 0.5 of $x_\beta$ against $x$ for six decoders; the three recent decoders are not in training.}
\label{fig:sweep_ablation}
\end{figure}

On the other 56 sets the range models reach .855 ($\beta<0$), .851 ($0<\beta<1$) and .858 ($\beta>1$) against .824 without scaling (one pass) and .889 with the full set, mean over three seeds, so the full set is the best choice on both groups. Table~\ref{tab:beta_range} in Section~\ref{sec:analysis} trains the detector with one range of $\beta$ at a time. Table~\ref{tab:beta_sweep} runs the sweep of Section~\ref{sec:sweep} on the same models, averaged over the eight decoders of the sweep. Figure~\ref{fig:sweep_ablation} shows the sweep per decoder for the four models of Table~\ref{tab:ladder}.

\begin{table}[h]\centering\small
\caption{Residual scaling sweep of the models of Table~\ref{tab:beta_range}. bAcc at 0.5 averaged over the eight decoders of the sweep, as a function of the scaling factor $\beta$ applied at test time.}
\label{tab:beta_sweep}
\setlength{\tabcolsep}{3.5pt}
\begin{tabular}{l cccccccccc}
\toprule
Training $\beta$ & $-1$ & $-.5$ & $-.25$ & $.25$ & $.5$ & $.71$ & $1$ & $1.25$ & $1.8$ & $2.8$ \\
\midrule
none (one pass) & .500 & .500 & .499 & .514 & .701 & .861 & .924 & .919 & .813 & .629 \\
$\{-.5,-.25\}$ & .969 & .955 & .834 & .500 & .681 & .829 & .912 & .939 & .959 & .947 \\
$\{.25,.5,.71\}$ & .498 & .499 & .498 & .808 & .957 & .976 & .965 & .917 & .710 & .531 \\
$\{1.25,1.8\}$ & .538 & .503 & .501 & .504 & .634 & .805 & .909 & .950 & .980 & .987 \\
all seven (Ours) & .967 & .918 & .742 & .776 & .937 & .964 & .971 & .972 & .976 & .982 \\
\bottomrule
\end{tabular}
\end{table}

Each model responds near the range of $\beta$ that it was trained on, and not to smaller values or to the opposite sign: the model trained on $\{.25,.5,.71\}$ is at chance at every negative $\beta$ and at .531 at $\beta=2.8$, and the model trained on $\{1.25,1.8\}$ is at chance at every $|\beta|\le.25$. The model trained on the negative values is the exception: it scores .912 to .959 at every $\beta\ge1$, so a reversed residual teaches the detector to respond to the magnitude of the residual and not to its sign. No range alone reproduces the response of the full set, in the sweep or on the recent generators (Table~\ref{tab:beta_range}).

\subsection{Public detectors on the sweep}
\label{app:public_sweep}

\paragraph{Detectors of 2025.}
Figure~\ref{fig:beta}b places the four public detectors of 2025 on the sweep. AlignedForensics and Stay-Positive have the largest decoder spread: at matched damage the two detectors score .97 to .99 on the 4-channel decoders and .49 to .65 on all four recent decoders (FLUX.1, CogView4 and Qwen-Image with 16 latent channels, FLUX.2 with 32). Amplifying the residual of a 16-channel decoder to the PSNR of the SD 2.1 reconstruction ($\beta=1.8$, 27.4~dB) leaves both detectors at .55 to .56, so neither detector misses the recent decoders for lack of damage: both detectors depend on the signed pattern of the training decoder. B-Free depends on the magnitude of the residual. On the recent decoders B-Free scores .59 at $\beta=1$, .74 at $\beta=1.8$ and .79 at $\beta=2.8$, so B-Free misses a residual as small as the residual of a recent decoder. DDA scores an AUROC of .26 at $\beta<0$: DDA rates a sharpened photograph as more real than the photograph, and amplification lowers the accuracy of DDA (.76 at $\beta=1$, .58 at $\beta=2.8$ on the recent decoders), so DDA reads a deficit of high-frequency content and not the residual.

\paragraph{Detectors of 2026.}
Figure~\ref{fig:beta}b places PROBE, DEAR-r and GenSign on the sweep of Section~\ref{sec:sweep}. PROBE, trained on the SD 2.1 data of B-Free and on detector-guided samples, reaches .96 on the 4-channel decoders at $\beta=1$ and falls above it (.69 at $\beta=2.8$), and reads the recent decoders at .67; DEAR-r reaches .90 and .69; GenSign .83 and .83. PROBE and DEAR-r are below chance on a reversed residual (AUROC of $x_{-0.5}$ against $x$: .37 and .38), so both detectors depend on the magnitude and on the sign of the residual of their training data as the detectors of 2025 do. GenSign is the exception. Its signature extractor learns the residuals of a decoder whose architecture is drawn at random at every pass, and one fifth of its training images are reconstructed by that decoder. GenSign detects the reversed residual (AUROC .85 on the 4-channel and .78 on the recent decoders) and keeps a bAcc of .83 from $\beta=1$ to $\beta=2.8$ on both groups. This response suggests that diverse training residuals weaken both dependencies. The accuracy is bounded by a false-positive rate of .34 on the 200 photographs.

\subsection{Robustness to post-processing}
\label{app:robust}
\begin{table}[h]\centering
\caption{Post-processing applied to the real and the generated images of the recent sets alike (200 pairs per generator): JPEG at qualities 95, 85, 75 and 60, Gaussian blur with $\sigma$ of 0.5, 1 and 1.5, and downscaling by 0.75 and 0.5. bAcc at 0.5 and AUROC, mean over the conditions of each group. Seen: post-processing in the training of each detector (J: JPEG, B: blur, R: downscaling; $^{\dagger}$from the paper; ?: not released). Every condition in Table~\ref{tab:robust}.}
\label{tab:robust_main}
\scriptsize\setlength{\tabcolsep}{2.8pt}
\begin{tabular}{l c cc cc cc cc cc}
\toprule
& & \multicolumn{2}{c}{Clean} & \multicolumn{2}{c}{JPEG} & \multicolumn{2}{c}{Blur} & \multicolumn{2}{c}{Downscaling} & \multicolumn{2}{c}{Mean of 9} \\
\cmidrule(lr){3-4}\cmidrule(lr){5-6}\cmidrule(lr){7-8}\cmidrule(lr){9-10}\cmidrule(lr){11-12}
Detector & Seen & bAcc & AUROC & bAcc & AUROC & bAcc & AUROC & bAcc & AUROC & bAcc & AUROC \\
\midrule
AF (R50) & J B & .745 & .921 & .647 & .849 & .705 & .906 & .553 & .800 & .645 & .857 \\
SP (R50) & J B & .715 & .960 & .620 & .904 & .646 & .918 & .540 & .801 & .611 & .886 \\
B-Free (DINOv2-B/14) & J B R$^{\dagger}$ & .775 & .832 & .732 & .754 & .732 & .761 & .614 & .654 & .706 & .734 \\
DDA (DINOv2-L/14) & J B R & .846 & .911 & .746 & .816 & .825 & .897 & .730 & .795 & .769 & .838 \\
PROBE (DINOv2-L/14) & ? & .860 & .953 & .792 & .892 & .800 & .899 & .643 & .763 & .762 & .865 \\
DEAR-r (R50) & J B & .899 & .963 & \textbf{.833} & \textbf{.911} & .870 & .946 & .723 & .808 & \textbf{.821} & \textbf{.900} \\
GenSign (CLIP-L/14) & -- & .837 & .948 & .584 & .675 & .647 & .848 & \textbf{.853} & \textbf{.934} & .665 & .790 \\
\midrule
Ours (DINOv2-B/7) & J R & \textbf{.950} & \textbf{.983} & .772 & .868 & \textbf{.890} & \textbf{.956} & .764 & .868 & .810 & .897 \\
\bottomrule
\end{tabular}
\end{table}

\begin{table}[h]\centering\small
\caption{\looseness=-1 Values of Figure~\ref{fig:robust}, with the true positive and false positive rates of our detector; best per column in bold over the public detectors and our detector. The two rows above the AUROC block are our detector with three passes and our detector with the original patch ($224$ crop, patch 14), which keeps residual scaling and two passes. The last block gives the AUROC in every condition.}
\label{tab:robust}
\setlength{\tabcolsep}{3pt}
\begin{tabular}{l c cccc ccc cc}
\toprule
& & \multicolumn{4}{c}{JPEG quality} & \multicolumn{3}{c}{Gaussian blur $\sigma$} & \multicolumn{2}{c}{Resize} \\
\cmidrule(lr){3-6}\cmidrule(lr){7-9}\cmidrule(lr){10-11}
Model & None & 95 & 85 & 75 & 60 & 0.5 & 1.0 & 1.5 & 0.75 & 0.5 \\
\midrule
Ours & \textbf{.950} & .832 & .799 & .753 & .704 & \textbf{.948} & \textbf{.901} & .822 & .851 & .677 \\
DDA & .846 & .808 & .760 & .730 & .686 & .838 & .824 & .812 & .778 & .682 \\
B-Free & .775 & .769 & .742 & .727 & .691 & .781 & .740 & .674 & .643 & .585 \\
AlignedForensics & .745 & .641 & .653 & .659 & .636 & .781 & .705 & .629 & .565 & .540 \\
Stay-Positive & .715 & .649 & .626 & .612 & .592 & .733 & .626 & .577 & .549 & .530 \\
PROBE & .860 & \textbf{.844} & .804 & .775 & .745 & .874 & .827 & .701 & .693 & .593 \\
DEAR-r & .899 & .837 & \textbf{.836} & \textbf{.829} & \textbf{.829} & .873 & .884 & \textbf{.854} & .793 & .652 \\
GenSign & .837 & .601 & .581 & .570 & .583 & .777 & .620 & .545 & \textbf{.866} & \textbf{.840} \\
\midrule
Ours, TPR & .930 & .709 & .648 & .571 & .487 & .951 & .845 & .705 & .707 & .360 \\
Ours, FPR & .030 & .045 & .051 & .065 & .079 & .055 & .042 & .062 & .005 & .007 \\
Ours, three passes & .957 & .837 & .780 & .736 & .699 & .946 & .900 & .806 & .858 & .685 \\
Ours, original patch & .843 & .795 & .755 & .697 & .642 & .864 & .828 & .751 & .710 & .618 \\
\midrule
\multicolumn{11}{l}{\textit{AUROC (threshold-free)}} \\
Ours & \textbf{.983} & .933 & .904 & .854 & .783 & \textbf{.988} & \textbf{.968} & .911 & .931 & .805 \\
DDA & .911 & .886 & .831 & .799 & .748 & .912 & .894 & .884 & .836 & .755 \\
B-Free & .832 & .813 & .767 & .741 & .695 & .837 & .768 & .680 & .648 & .659 \\
AlignedForensics & .921 & .881 & .850 & .835 & .830 & .927 & .917 & .875 & .835 & .765 \\
Stay-Positive & .960 & .915 & .910 & .901 & .891 & .951 & .938 & .867 & .870 & .731 \\
PROBE & .953 & \textbf{.947} & .909 & .877 & .834 & .953 & .925 & .819 & .812 & .714 \\
DEAR-r & .963 & .918 & \textbf{.912} & \textbf{.902} & \textbf{.911} & .957 & .945 & \textbf{.937} & .871 & .745 \\
GenSign & .948 & .664 & .688 & .689 & .656 & .936 & .839 & .769 & \textbf{.946} & \textbf{.922} \\
\bottomrule
\end{tabular}
\end{table}

We apply JPEG compression, Gaussian blur and downscaling to 200 real and 200 generated images of each recent set, the same operation to both classes, and score the detectors at the fixed threshold (Figure~\ref{fig:robust}, Table~\ref{tab:robust}). Our detector has the highest accuracy in three of the ten conditions (clean and blur at $\sigma=0.5$ and $1.0$), DEAR-r in four (JPEG at qualities 85, 75 and 60, and blur at $\sigma=1.5$), PROBE at JPEG quality 95 and GenSign at both downscaling factors. Averaged over the ten conditions our detector and DEAR-r are close (.824 and .829); DEAR-r, trained on aligned real and fake pairs with post-processing, holds under JPEG (.829 at quality 75 against .753) at close to three times our false positive rate on clean images (.082 against .030), and PROBE loses under blur and downscaling (.701 at $\sigma=1.5$, .693 at downscaling by 0.75). GenSign loses the most under JPEG (.24 at quality 95). Our detector also loses accuracy: JPEG at quality 95 removes .12, and every condition but blur at $\sigma=0.5$ removes more from our detector than from DDA. The loss comes from missed generated images: the true positive rate falls from .930 to .709 at quality 95 and to .487 at quality 60, while the false positive rate stays below .09 in every condition. A post-processed generated image is therefore rated real, and a post-processed photograph is not rated fake. DDA has a false positive rate of .147 to .172 before and after blur, and AlignedForensics and Stay-Positive have a false positive rate near zero with a true positive rate that falls to .08 and .06 after~downscaling~by~0.5.

\paragraph{Source of the JPEG loss.} Four measurements locate the loss of our detector under JPEG. (i)~Operating point: at quality 95 our detector has a lower false-positive rate than DEAR-r (.045 against .087). With one threshold for the eleven sets, chosen to match the false-positive rate of DEAR-r, our TPR at qualities 95, 85, 75 and 60 is .786, .764, .634 and .464, against .762, .779, .759 and .741 for DEAR-r. At the fixed threshold, the loss at quality 95 (.118) splits into .094 of lost ranking and .024 of threshold shift. (ii)~Generators: the loss concentrates on the four sets of the FLUX.1 autoencoder (FLUX.1, FLUX.1-i, Krea and Z-Image; TPR .88 to .49 at quality 95) and is small on SD~3 and DC-AE (.98 to .91). Across the eleven sets the loss of TPR grows as the residual amplitude of Figure~\ref{fig:decoders}a falls (Spearman $\rho=-.73$, $p=.010$; DEAR-r $\rho=-.61$). On the FLUX.1 sets our detector remains above B-Free, DDA and PROBE at every quality (bAcc .720, .671, .637 and .598, against at most .696, .611, .567 and .536). (iii)~Chroma: at the same qualities without chroma subsampling (4:4:4), our bAcc rises from .832, .799, .753 and .704 to .855, .835, .785 and .743, which recovers a fifth of the loss at quality 95, whereas the bAcc of DEAR-r falls from .837 to .789 at quality 95. (iv)~Augmentation strength: JPEG on half of the training items, all with standard tables at qualities 40 to 90, close to the augmentation of DEAR-r, raises the mean over the four qualities from .772 to .781 and lowers the clean bAcc from .950 to .935. The loss therefore comes from compression removing the fine residual, not from insufficient JPEG augmentation in training.

\subsection{Feature space of the ablation models}
\label{app:feat}
For each model of Table~\ref{tab:ladder} we measure where the recent generated images fall in the feature space of that model, the 768-dimensional vector that the linear layer reads. The reference pool consists of 600 photographs of the X-AIGD test split, none in training, and 600 training-like fakes made from 300 of these photographs with the SD 2.1 autoencoder: 200 single reconstructions, 200 second passes, 100 scaled residuals of the first pass and 100 scaled residuals of the second pass, with the seven training values of $\beta$ in equal numbers. For each query image we find the cosine nearest neighbour in the pool. The \emph{coverage} of a query set is the fraction of query images whose nearest neighbour is a fake, and the miss rate is the fraction of query images below the threshold. The queries are 300 images for each generator.

\begin{figure}[h]\centering
\includegraphics[width=\linewidth]{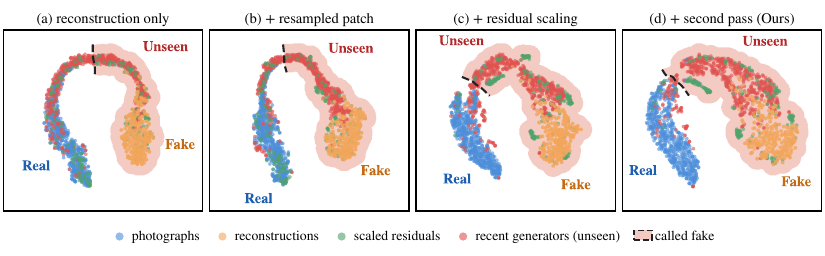}
\caption{\looseness=-1 Feature space of the four models of Table~\ref{tab:ladder}. Each panel is a t-SNE embedding of the features of one model: the pool of photographs and training-like fakes together with recent generated images. The shaded area with the dashed outline is the region where the model calls the neighbouring images fake.}
\label{fig:featspace}
\end{figure}

\begin{table}[h!]\centering\footnotesize
\caption{Coverage and miss rate of the recent generators in the feature space of each model of Table~\ref{tab:ladder} (columns 1 to 4: reconstruction only, + resampled patch, + residual scaling, + second pass), and the kind of the nearest training-like fake for our model: a reconstruction after one or two passes, or a scaled residual of either pass.}
\label{tab:feat}
\setlength{\tabcolsep}{3pt}
\resizebox{\linewidth}{!}{\begin{tabular}{l cccc cccc cccccc}
\toprule
& \multicolumn{4}{c}{Coverage} & \multicolumn{4}{c}{Miss rate} & \multicolumn{6}{c}{Nearest fake (Ours)} \\
\cmidrule(lr){2-5}\cmidrule(lr){6-9}\cmidrule(lr){10-15}
& & & & & & & & & 1 pass & 2 passes & \multicolumn{2}{c}{scaled, 1 pass} & \multicolumn{2}{c}{scaled, 2 passes} \\
\cmidrule(lr){12-13}\cmidrule(lr){14-15}
Generator & 1 & 2 & 3 & 4 & 1 & 2 & 3 & 4 & & & $\beta>0$ & $\beta<0$ & $\beta>0$ & $\beta<0$ \\
\midrule
FLUX.1 & .59 & .96 & .98 & .97 & .33 & .05 & .02 & .03 & .25 & .24 & .29 & .00 & .21 & .00 \\
FLUX.1 (iPh.) & .58 & .98 & .97 & .96 & .43 & .05 & .03 & .03 & .23 & .22 & .23 & .00 & .32 & .00 \\
Krea & .28 & .62 & .49 & .62 & .87 & .65 & .44 & .31 & .19 & .29 & .10 & .10 & .16 & .17 \\
Z-Image & .33 & .76 & .79 & .82 & .75 & .46 & .14 & .10 & .17 & .33 & .31 & .02 & .18 & .01 \\
SD 3 & .94 & 1.00 & 1.00 & 1.00 & .03 & .00 & .00 & .00 & .46 & .39 & .05 & .00 & .11 & .00 \\
SD 3.5L & .96 & 1.00 & 1.00 & 1.00 & .01 & .00 & .00 & .00 & .29 & .58 & .04 & .00 & .08 & .00 \\
SD 3.5L (iPh.) & .94 & 1.00 & 1.00 & 1.00 & .03 & .00 & .00 & .00 & .38 & .38 & .05 & .00 & .19 & .00 \\
CogView4 & .43 & .80 & .91 & .91 & .50 & .21 & .05 & .05 & .14 & .08 & .46 & .00 & .32 & .00 \\
Qwen & .62 & .92 & .96 & .96 & .33 & .10 & .03 & .02 & .08 & .12 & .41 & .00 & .38 & .00 \\
FLUX.2 & .68 & .92 & .83 & .81 & .26 & .13 & .14 & .14 & .07 & .14 & .41 & .00 & .38 & .00 \\
Sana & .86 & .89 & .84 & .90 & .10 & .14 & .14 & .05 & .28 & .36 & .20 & .02 & .13 & .00 \\
\midrule
Mean & .66 & .89 & .89 & .90 & .33 & .16 & .09 & .07 & .23 & .29 & .23 & .01 & .22 & .02 \\
\bottomrule
\end{tabular}}
\end{table}

The resampled patch raises the coverage of the recent generators from .66 to .89 (Table~\ref{tab:feat}): the recent generated images move next to the training fakes. Residual scaling leaves the coverage unchanged and nearly halves the miss rate, from .16 to .09: the same images move further from the photographs. The pool share of each kind of fake is one third for one pass, one third for two passes, and one sixth for the scaled residuals of each pass, of which five sevenths have $\beta>0$; the nearest fake of a recent generated image is a positive scaling of either pass more often than its share (.23 and .22 against .12 each) and a negative scaling almost never (.03 in total), and the scaled second passes are chosen as often as the scaled first passes. Krea and FLUX.2, the two weakest recent sets, have the lowest coverage (.62 and .81). The GAN sets have a coverage of .18 with the first model and .40 with ours, and the held-out photographs have a fake nearest neighbour in .10 and .02 of the cases. A t-SNE embedding of the features (Figure~\ref{fig:featspace}) shows the same change: the features of every model lie close to one curve, the photographs at one end and the training fakes at the other, and as the components are added the recent generated images move from the photograph end toward the fake end of the curve.

\needspace{10\baselineskip}
\subsection{Threshold-free metrics of the ablation}
\label{app:ladder_metrics}
Table~\ref{tab:ladder_metrics} reports the AUROC, the AP and the TPR at 1\% FPR for the ablation of Table~\ref{tab:ladder}. The resampled patch raises the AUROC on the recent sets to .982, and the later components keep this AUROC within the spread over seeds. Residual scaling raises every metric on the other 56 sets and the TPR at 1\% FPR on both groups.

\begin{table}[h]\centering
\caption{Ablation of Table~\ref{tab:ladder} with threshold-free metrics, mean $\pm$ standard deviation over three training seeds. bAcc at 0.5, AUROC, AP and TPR at 1\% FPR (TPR@1\%), each the mean over the sets of the group; FPR on the reals of all benchmarks. Best per column in bold.}
\label{tab:ladder_metrics}
\scriptsize\setlength{\tabcolsep}{3pt}
\resizebox{\linewidth}{!}{\begin{tabular}{l cccc cccc c}
\toprule
& \multicolumn{4}{c}{Recent 11} & \multicolumn{4}{c}{Other 56} & \\
\cmidrule(lr){2-5}\cmidrule(lr){6-9}
Training & bAcc & AUROC & AP & TPR@1\% & bAcc & AUROC & AP & TPR@1\% & FPR \\
\midrule
Reconstruction only & .828$\pm$.004 & .938$\pm$.006 & .941$\pm$.004 & .648$\pm$.013 & .816$\pm$.004 & .905$\pm$.008 & .906$\pm$.006 & .639$\pm$.016 & .015$\pm$.002 \\
+ resampled patch & .921$\pm$.005 & \textbf{.982$\pm$.004} & .984$\pm$.003 & .862$\pm$.006 & .824$\pm$.002 & .917$\pm$.006 & .917$\pm$.007 & .672$\pm$.005 & \textbf{.006$\pm$.001} \\
+ residual scaling & .948$\pm$.003 & .979$\pm$.001 & .984$\pm$.001 & .885$\pm$.011 & .884$\pm$.002 & .947$\pm$.002 & .948$\pm$.002 & .750$\pm$.007 & .039$\pm$.004 \\
+ second pass (Ours) & \textbf{.950$\pm$.006} & .981$\pm$.002 & \textbf{.985$\pm$.002} & \textbf{.895$\pm$.013} & \textbf{.889$\pm$.006} & \textbf{.954$\pm$.004} & \textbf{.955$\pm$.004} & \textbf{.751$\pm$.014} & .042$\pm$.000 \\
\bottomrule
\end{tabular}}
\end{table}

\needspace{10\baselineskip}
\subsection{Calibrated thresholds}
\label{app:calib}
Table~\ref{tab:calib} reports bAcc on the recent sets with the threshold of every detector chosen again under four protocols. In each protocol the threshold maximizes bAcc on the calibration images, and among tied thresholds we take the one closest to the default. (i)~One common validation set: 200 held-out photographs of our SA-1B pool and their SD 2.1 reconstructions. (ii)~Data close to the training set of each detector, with 200 real and 200 generated images: the validation split of the latent-diffusion training data of AlignedForensics and Stay-Positive (COCO and LSUN photographs with LDM images) for these two and for DEAR-r, which prunes AlignedForensics; COCO photographs and their SD~2 reconstructions, the training data of DDA, for DDA and, as the closest available substitute, for B-Free and PROBE; the GenImage SD~1.4 training split for GenSign; and set (i) for our detector. Images that occur in the test sets are excluded. (iii)~One threshold for all 67 test sets, chosen on a random half of the images of each set and evaluated on the other half (two folds, five seeds). (iv)~A separate threshold for each generator, chosen on its own test images, an upper bound that is not available in deployment. Our detector is first on the recent sets under every protocol, and its default threshold is within .006 of its upper bound. Among the baselines, AlignedForensics and Stay-Positive gain the most from calibration. On the other 56 sets PROBE and B-Free remain above our detector under every protocol, and DDA is above our detector under (i) and (ii).

\begin{table}[h]\centering
\caption{bAcc on the recent sets with the default threshold (0.5; 0 for B-Free) and with thresholds calibrated under the four protocols of Appendix~\ref{app:calib}. Protocol (iv) chooses the threshold on the test images and is an upper bound.}
\label{tab:calib}
\small
\begin{tabular*}{\linewidth}{@{\extracolsep{\fill}} l ccccc}
\toprule
Detector & \shortstack{Default\\threshold} & \shortstack{(i) Common\\validation set} & \shortstack{(ii) Training\\data of each} & \shortstack{(iii) One threshold,\\held-out halves} & \shortstack{(iv) Per generator,\\upper bound} \\
\midrule
AlignedForensics & .747 & .709 & .826 & .812 & .875 \\
Stay-Positive & .709 & .678 & .840 & .884 & .910 \\
B-Free & .773 & .751 & .777 & .775 & .799 \\
DDA & .830 & .841 & .839 & .841 & .857 \\
PROBE & .851 & .812 & .847 & .869 & .904 \\
DEAR-r & .897 & .814 & .899 & .886 & .918 \\
GenSign & .852 & .895 & .777 & .894 & .912 \\
\midrule
Ours & \textbf{.950} & \textbf{.936} & \textbf{.936} & \textbf{.951} & \textbf{.956} \\
\bottomrule
\end{tabular*}
\end{table}

\section{Limitations}
\label{app:limitations}
\looseness=-1 Our method targets generators with a learned latent decoder; GANs and pixel-space models fall outside its scope, where broader detectors such as B-Free remain preferable.
Closed generators are outside the scope of our claim because their architecture is unknown, yet our detector is the most accurate of eight detectors on the three closed generators that we tested (Appendix~\ref{app:closed}).
Residual scaling brings a modest rise in false positives, and one recent generator, Krea, is detected less reliably than others on the same decoder; we leave its cause to future work.
Heavy JPEG compression removes part of the fine residual that reconstruction-based detectors (ours included) read, and therefore lowers accuracy most on the generators with the finest residuals (Section~\ref{sec:robust}); we leave this problem to future work.

\makeatletter\setlength{\@fptop}{0pt}\makeatother
\needspace{8\baselineskip}
\section{Closed-Source Generators}
\label{app:closed}
Our claim covers open generators, whose decoder we can inspect. Closed generators exist in many versions and change without notice. We therefore report closed generators here as an additional test and not as part of the main claim.

\paragraph{Setup.}
We generated images with three closed generators through public APIs: GPT Image 2, Nano Banana 2 (Gemini 3.1 Flash Image) and Qwen Image 2.1 Pro. Each request contained only the text prompt of an X-AIGD test photograph and asked for a square image, at medium quality for GPT Image 2 and at the 1K setting for the other two. All three generators returned $1024\times1024$ PNG images. We used 200 prompts, selected by the rule of the robustness test (Section~\ref{sec:robust}), and paired each image with the X-AIGD photograph of the same prompt. Every detector uses its fixed threshold (0.5, and 0 for the logit of B-Free). We also generated 19 images each with Nano Banana Pro and Nano Banana 2.1, which returns JPEG.

\paragraph{Results.}
Table~\ref{tab:closed} gives the results. Our detector reaches a mean bAcc of .983 over the three generators, with an AUROC of .998 and a TPR of .975 at 1\% FPR, and its bAcc remains above .97 on each generator. These are the highest means of the eight detectors in bAcc, AUROC, AP and TPR at 1\% FPR, at a false-positive rate of .020. DEAR-r is second in bAcc (.953) and flags .075 of the photographs. The accuracy of the other detectors depends on the generator. AlignedForensics and Stay-Positive reach .96 and .99 on Nano Banana 2 and .54 to .59 on the other two generators. B-Free remains near chance (.540) and scores the GPT Image 2 images as more real than the photographs (AUROC .182). On Nano Banana Pro and Nano Banana 2.1, our detector detects every generated image and calls one of the 19 photographs generated (bAcc .974).

\begin{table}[h]\centering
\caption{Closed generators, 200 pairs per generator with the X-AIGD photograph of the same prompt. bAcc at the fixed threshold per generator, then the mean over the three generators of bAcc, AUROC, AP, TPR at 1\% FPR and the false-positive rate on the photographs (FPR, lower is better). Last two columns: bAcc on 19 pairs each. Best per column in bold; detector names as in Table~\ref{tab:sa1b_recent11}.}
\label{tab:closed}
\scriptsize\setlength{\tabcolsep}{3.4pt}
\begin{tabular}{l ccc ccccc cc}
\toprule
& \multicolumn{3}{c}{bAcc} & \multicolumn{5}{c}{Mean over the three} & \multicolumn{2}{c}{bAcc, 19 pairs} \\
\cmidrule(lr){2-4}\cmidrule(lr){5-9}\cmidrule(lr){10-11}
Detector & \shortstack{GPT\\Image 2} & \shortstack{Nano\\Banana 2} & \shortstack{Qwen Image\\2.1 Pro} & bAcc & AUROC & AP & TPR@1\% & FPR & \shortstack{Nano\\Banana Pro} & \shortstack{Nano\\Banana 2.1} \\
\midrule
AF & .590 & .960 & .557 & .703 & .933 & .932 & .485 & \textbf{.000} & \textbf{1.000} & .895 \\
SP & .542 & \textbf{.992} & .575 & .703 & .966 & .963 & .507 & .005 & \textbf{1.000} & \textbf{1.000} \\
B-Free & .495 & .525 & .600 & .540 & .459 & .543 & .058 & .040 & .526 & .579 \\
DDA & .752 & .895 & .867 & .838 & .916 & .924 & .475 & .140 & .816 & .842 \\
PROBE & .732 & .847 & .963 & .848 & .969 & .971 & .742 & .005 & .789 & .868 \\
DEAR-r & .945 & .963 & .950 & .953 & .995 & .996 & .925 & .075 & .974 & .974 \\
GenSign & .805 & .772 & .840 & .806 & .879 & .802 & .005 & .320 & .763 & .737 \\
\midrule
Ours & \textbf{.985} & .978 & \textbf{.985} & \textbf{.983} & \textbf{.998} & \textbf{.998} & \textbf{.975} & .020 & .974 & .974 \\
\bottomrule
\end{tabular} \mbox{}
\end{table}

\paragraph{Residual of a closed generator.}
These generators are closed, so we cannot verify how these generators produce an image. All three accept an input image for editing, so a request to return an image passes the image through the encoding and generation path of the generator. Recent large generators, such as the open Qwen-Image, FLUX and SD 3 families, end this path with a learned decoder from a latent grid to pixels, and we assume that the three closed generators do the same. We therefore treat the difference between the input and the returned image as an approximate residual of this decoder. The assumption covers recent latent generators, not GANs or pixel-space diffusion models (Section~\ref{sec:results}). We gave each generator ten X-AIGD test photographs ($1024\times1024$ center crops) with the instruction ``Return this exact image without any changes.'' No returned image equals its input. Table~\ref{tab:closed_resid} compares this difference with the residuals of open autoencoders. The PSNR to the input is 24 to 28~dB, at the level of the SD 2.1 reconstruction (26.6~dB) and below the recent open autoencoders (31 to 34~dB). After the DINOv2-B patch embedding, the difference keeps .48 to .69 of the amplitude of the photograph with the 14-px filters and .61 to .79 with the 7-px filters, again at the level of SD 2.1 (Figure~\ref{fig:decoders}c). The difference also contains small changes of color and content, so these values are approximate. A weak residual therefore does not explain the low accuracy of several baselines on these generators.

\begin{table}[h]\centering
\caption{\looseness=-1 Size of the residual. Closed generators: difference between the returned image and the input, ten $1024\times1024$ inputs each. Open autoencoders: reconstruction residual on $512$ crops (PSNR on the first 50 photographs of the reconstruction sets, token amplitude from Figure~\ref{fig:decoders}c). Token amplitude: RMS of the residual after the DINOv2-B patch embedding relative to the photograph, with 14-px and 7-px filters, on a $224$ crop. Inputs differ in scale; the comparison is approximate.}
\label{tab:closed_resid}
\small\setlength{\tabcolsep}{6pt}
\begin{tabular}{l l c cc}
\toprule
& & & \multicolumn{2}{c}{Token amplitude} \\
\cmidrule(lr){4-5}
& Generator & PSNR (dB) & 14 px & 7 px \\
\midrule
\multirow{3}{*}{Closed} & GPT Image 2 & 26.4 & .544 & .685 \\
& Nano Banana 2 & 28.1 & .478 & .614 \\
& Qwen Image 2.1 Pro & 23.7 & .691 & .791 \\
\midrule
\multirow{5}{*}{Open} & SD 2.1 & 26.6 & .611 & .741 \\
& FLUX.1 & 31.7 & .323 & .509 \\
& FLUX.2 & 33.5 & .256 & .435 \\
& Qwen-Image & 31.4 & .386 & .541 \\
& CogView4 & 33.0 & .266 & .425 \\
\bottomrule
\end{tabular} \mbox{}
\end{table}

\paragraph{Scaling sweep on the closed residual.}
We applied the scaling sweep of Section~\ref{sec:sweep} to this residual, $x_\beta=x+\beta r$ for the input photograph $x$ and its residual $r$, at seven values of $\beta$. Table~\ref{tab:closed_sweep} reports the fraction of the 30 images (ten per generator) called fake at each $\beta$. Every baseline peaks at $\beta=0.5$ or $\beta=1$, the image as returned. Six baselines call at most .27 of the images fake at $\beta=2.8$ and no image at $\beta\le-0.5$. GenSign calls .97 of the images fake at $\beta=2.8$, .53 at $\beta=-0.5$ and .73 at $\beta=-1$, and flags .10 of the photographs. Our detector calls at least .90 of the images fake at $\beta=-1$, $-0.5$, $1.8$ and $2.8$, and none of the photographs. The sign reading, the AUROC of $x_{-0.5}$ against $x$, is .99 for our detector, .80 for GenSign and .14 to .55 for the other baselines. The closed residuals thus follow the pattern of the open decoders in Section~\ref{sec:sweep}: six baselines depend on the magnitude and the sign of the residual, and our detector responds to both signs and to amplified residuals, the range that Residual Family Augmentation trains on (Section~\ref{sec:method}).

\begin{table}[h]\centering
\caption{Scaling sweep on the residual of the closed generators, $x_\beta=x+\beta r$ with $r$ the difference between the returned image and the input $x$, ten inputs per generator. Fraction of the 30 images called fake at the fixed threshold, false-positive rate on the inputs (FPR), and the AUROC of $x_{-0.5}$ against $x$ (sign reading, Section~\ref{sec:sweep}). Detector names as in Table~\ref{tab:sa1b_recent11}.}
\label{tab:closed_sweep}
\small\setlength{\tabcolsep}{4.5pt}
\begin{tabular}{l ccccccc c c}
\toprule
& \multicolumn{7}{c}{Fraction called fake at $\beta$} & & \\
\cmidrule(lr){2-8}
Detector & $-1$ & $-0.5$ & $0.25$ & $0.5$ & $1$ & $1.8$ & $2.8$ & FPR & Sign \\
\midrule
AF & .00 & .00 & .00 & .00 & .43 & .03 & .00 & .00 & .32 \\
SP & .00 & .00 & .00 & .00 & .37 & .23 & .00 & .00 & .44 \\
B-Free & .00 & .00 & .00 & .00 & .27 & .13 & .10 & .00 & .55 \\
DDA & .00 & .00 & .60 & .97 & .93 & .13 & .03 & .20 & .14 \\
PROBE & .00 & .00 & .00 & .03 & .77 & .23 & .00 & .00 & .34 \\
DEAR-r & .00 & .00 & .03 & .63 & 1.00 & .70 & .27 & .00 & .24 \\
GenSign & .73 & .53 & .57 & 1.00 & 1.00 & .97 & .97 & .10 & .80 \\
\midrule
Ours & .93 & .93 & .67 & .97 & 1.00 & .90 & .93 & .00 & .99 \\
\bottomrule
\end{tabular} \mbox{}
\end{table}

\end{document}